\documentclass[pdflatex,sn-mathphys-num]{sn-jnl}

\usepackage{graphicx}%
\usepackage{multirow}%
\usepackage{amsmath,amssymb,amsfonts}%
\usepackage{amsthm}%
\usepackage{mathrsfs}%
\usepackage[title]{appendix}%
\usepackage{xcolor}%
\usepackage{textcomp}%
\usepackage{manyfoot}%
\usepackage{booktabs}%
\usepackage{algorithm}%
\usepackage{algorithmicx}%
\usepackage{algpseudocode}%
\usepackage{listings}%

\theoremstyle{thmstyleone}%
\theoremstyle{thmstyletwo}%

\theoremstyle{thmstylethree}%

\makeatletter
\def\printabstract{%
    \clearpage
    \ifx\@abstract\empty\else
        \@abstract
    \fi
    \par
}
\makeatother

\begin{document}

\title[Article Title2]{Hierarchical Structural Uncertainty: A General Framework for Representing Uncertainty in Predictive Models}


\author*[1,2]{\fnm{Gabriela} \sur{Czanner}}\email{g.czanner@soton.ac.uk}

\author[1,2]{\fnm{Martina} \sur{Billichova}} 

\author[2]{\fnm{Dmytro} \sur{Furman}}

\author[2]{\fnm{Michal} \sur{Luley}}

\author[3]{\fnm{Sirma} \sur{Orguc}}

\author[1]{\fnm{Nery} \sur{A. Riquelme Granada}} 

\author[2,4]{\fnm{Silvester} \sur{Czanner}}

\author[3,5]{\fnm{Emery N.} \sur{Brown}}

\affil*[1]{\orgdiv{School of Electronics and Computer Science}, \orgname{Univeristy of Southampton}, \orgaddress{\street{Street}, \city{Southampton}, \postcode{SO171 BJ}, \country{United Kingdom}}}

\affil[2]{\orgdiv{Faculty of Informatics and Information Technologies}, \orgname{Slovak University of Technology, Bratislava}, \orgaddress{\street{Ilkovicova}, \city{Bratislava 4}, \postcode{842 16}, \country{Slovakia}}}

\affil[3]{\orgdiv{Picower Institute for Learning and Memory, Department of Brain and Cognitive Sciences}, \orgname{Massachusetts Institute of Technology}, \orgaddress{\street{Vassar Street}, \city{Cambridge}, \postcode{02139}, \state{MA}, \country{USA}}}

\affil[4]{\orgdiv{School of Computer and Engineering Sciences}, \orgname{University of Chester}, \orgaddress{\street{Delamere Street}, \city{Chester}, \postcode{CH1 4DS}, \country{United Kingdom}}}

\affil[5]{\orgdiv{Department of Anesthesiology}, \orgname{Harvard Medical School and Massachusetts General Hospital}, \orgaddress{\city{Boston}, \postcode{02115}, \state{MA}, \country{USA}}}


\abstract{Predictive models increasingly support decision-making across artificial intelligence, machine learning, statistics, and the sciences. Although substantial progress has been made in estimating, calibrating, and decomposing predictive uncertainty, existing approaches typically represent uncertainty only after marginalisation into a predictive distribution. This aggregation collapses structurally distinct sources of uncertainty into a single predictive summary, limiting the interpretability of predictive uncertainty and its relevance for downstream decision-making.

We introduce Hierarchical Structural Uncertainty (HSU), a general framework for representing uncertainty in predictive models prior to marginalisation. Rather than proposing another uncertainty metric, HSU preserves the hierarchical structure of uncertainty throughout the prediction process, explicitly representing uncertainty arising from limited knowledge (epistemic uncertainty) and variability inherent to the data-generating process (aleatoric uncertainty). The framework is model-agnostic and applicable across both statistical and machine-learning models.

Building on this representation, we introduce the Window of Possibilities (WOP), a decision-aware representation that characterises the stability of threshold-based decisions by jointly considering predictive uncertainty and threshold proximity. We establish theoretical properties of the proposed framework, including a notion of dominance under which decisions remain stable whenever the predictive interval lies entirely on one side of a decision threshold. Through theoretical analysis, simulation studies, and biomedical applications, we demonstrate that preserving the structural representation of uncertainty reveals distinctions between predictive scenarios that are indistinguishable under conventional marginal uncertainty summaries.

HSU establishes uncertainty representation as a methodological layer that complements existing approaches to uncertainty estimation, calibration, and decomposition. More broadly, it provides a principled foundation for representing uncertainty in predictive models and for propagating uncertainty transparently from model construction to prediction and decision-making. }

\keywords{predictive uncertainty, uncertainty quantification, hierarchical models, decision stability, trustworthy AI}



\maketitle

\section{Introduction}\label{sec1}

Quantifying uncertainty in individual predictions is central to the interpretation and deployment of predictive models across artificial intelligence, machine learning, and statistical inference. Over the past decade, uncertainty quantification (UQ) has emerged as a rapidly developing field devoted to estimating, calibrating, and decomposing predictive uncertainty~\cite{Hullermeier2021, Gawlikowski2023}. Despite this progress, comparatively little attention has been paid to a complementary question: how predictive uncertainty itself should be represented within predictive models.

A prominent paradigm is distributional UQ, in which a full predictive distribution is modelled rather than a point estimate. This approach has been widely adopted in image-based inference, where techniques such as Monte Carlo dropout~\cite{Gal2016} enable approximate predictive distributions in deep neural networks~\cite{Leibig2017, Whata2024}. Distributional approaches have been applied in cybersecurity~\cite{Yang2024}, intelligent transportation systems~\cite{Timans2023}, multimodal prediction~\cite{Lorenzi2019, Ahmed2023}, survival analysis~\cite{Hughes2017, Hughes2018}, and pixel-wise segmentation with spatially uncertainty maps~\cite{Huang2023, Wang2019}. Regardless of the modelling framework, predictive uncertainty is typically represented only after marginalisation into a predictive distribution, providing a compact summary of the uncertainty associated with an individual prediction.

Despite these advances, current approaches to distributional UQ typically construct predictive distributions for both the outcome 
$Y$ and the associated probability $p$, and use them jointly to characterise uncertainty. While these representations provide useful summaries, they do not preserve the structural origin of uncertainty. In particular, uncertainty is typically defined or interpreted after marginalisation over latent variables and model parameters, which obscures the distinction between epistemic and aleatoric variability. As a consequence, distinct generative configurations may induce indistinguishable predictive summaries (see Methods Section~\ref{sec:meth-two-cases}), limiting interpretability and decision relevance.

\subsection{It is well known that providing a point estimate of probability is one way algorithms express uncertainty, and that this is not sufficient} 
\begin{figure}
\centering
\includegraphics[width=.7\linewidth]{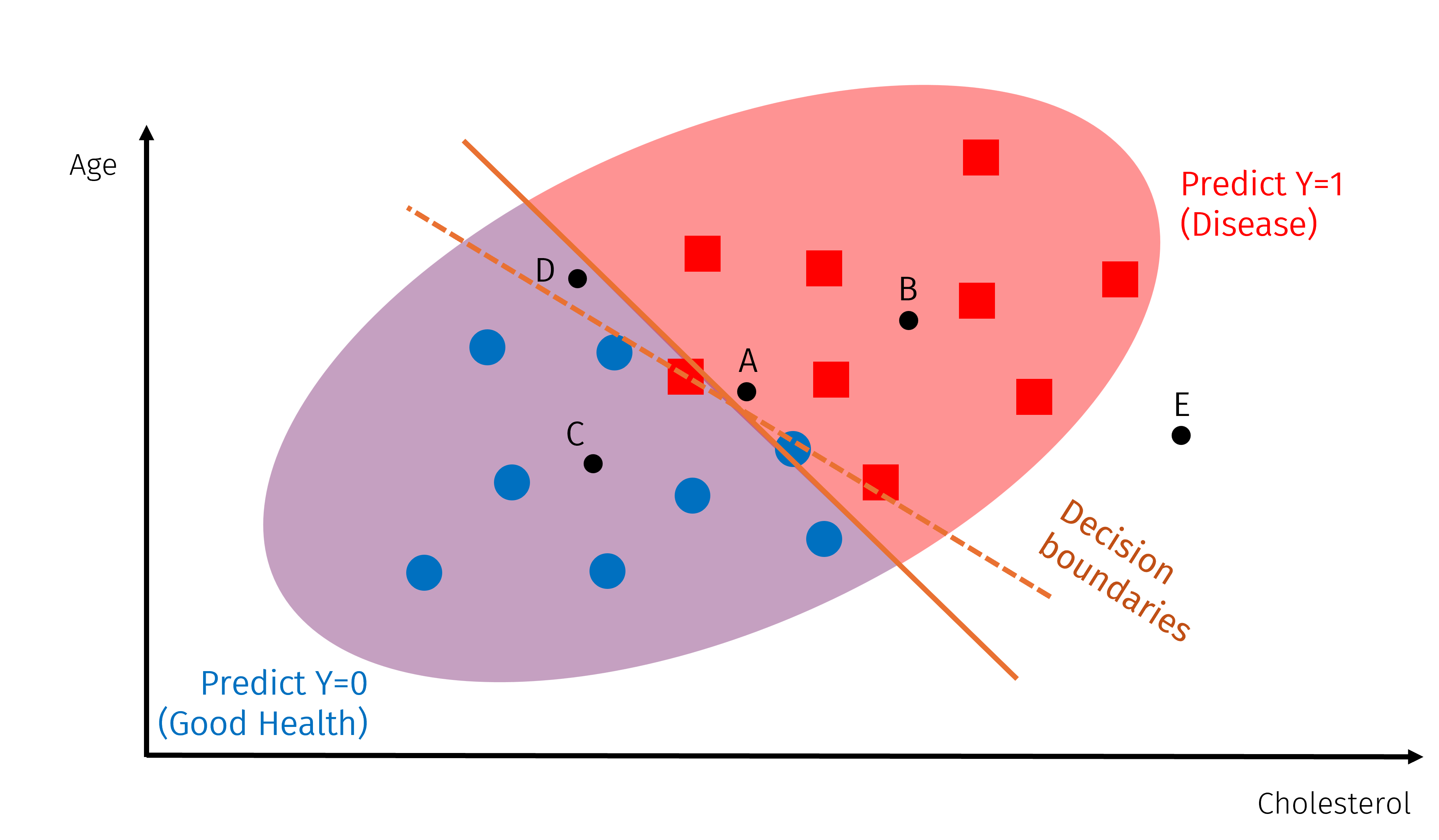}
\caption{Distinguishing epistemic and aleatoric uncertainty.  Two overlapping class regions (red: Y=1, disease; blue: Y=0, healthy) illustrate variability in feature space (e.g., age and cholesterol). The solid line denotes a learned decision boundary, while the dashed line represents a plausible alternative under epistemic (model) uncertainty. Points near the boundary (e.g., A) reflect aleatoric uncertainty due to intrinsic class overlap. Regions such as B correspond to stable predictions, whereas D illustrates epistemic uncertainty arising from limited information that could shift the boundary. Point E highlights uncertainty under extrapolation. These distinct uncertainty sources need to propagate differently to decision outcomes.}
\label{fig:fig1}
\end{figure}

When the estimated predicted probability is close to 0.5, the model is sometimes described as uncertain about the outcome (Fig.~\ref{fig:fig1}A), reflecting what is commonly termed aleatoric uncertainty (AU). Conversely, probabilities near 0 or 1 are typically interpreted as indicating high confidence (Fig.~\ref{fig:fig1}B,C). However, this interpretation can be misleading. A predicted probability is itself an estimate learned from finite data and is therefore subject to variability. Small perturbations in the training sample may lead to substantial changes in the predicted probability (Fig.~\ref{fig:fig1}D), particularly for subjects located at the margins of the data distribution. For out-of-distribution (OOD) i.e. atypical subjects, the model may produce extreme probabilities while extrapolating beyond observed data (Fig.~\ref{fig:fig1}E), reflecting epistemic uncertainty (EU). Thus, a probability reported as a single number neither distinguishes intrinsic randomness from knowledge-dependent variability nor conveys its own estimation uncertainty.

\begin{figure*}[t!]
\centering
\includegraphics[width=0.96\linewidth]{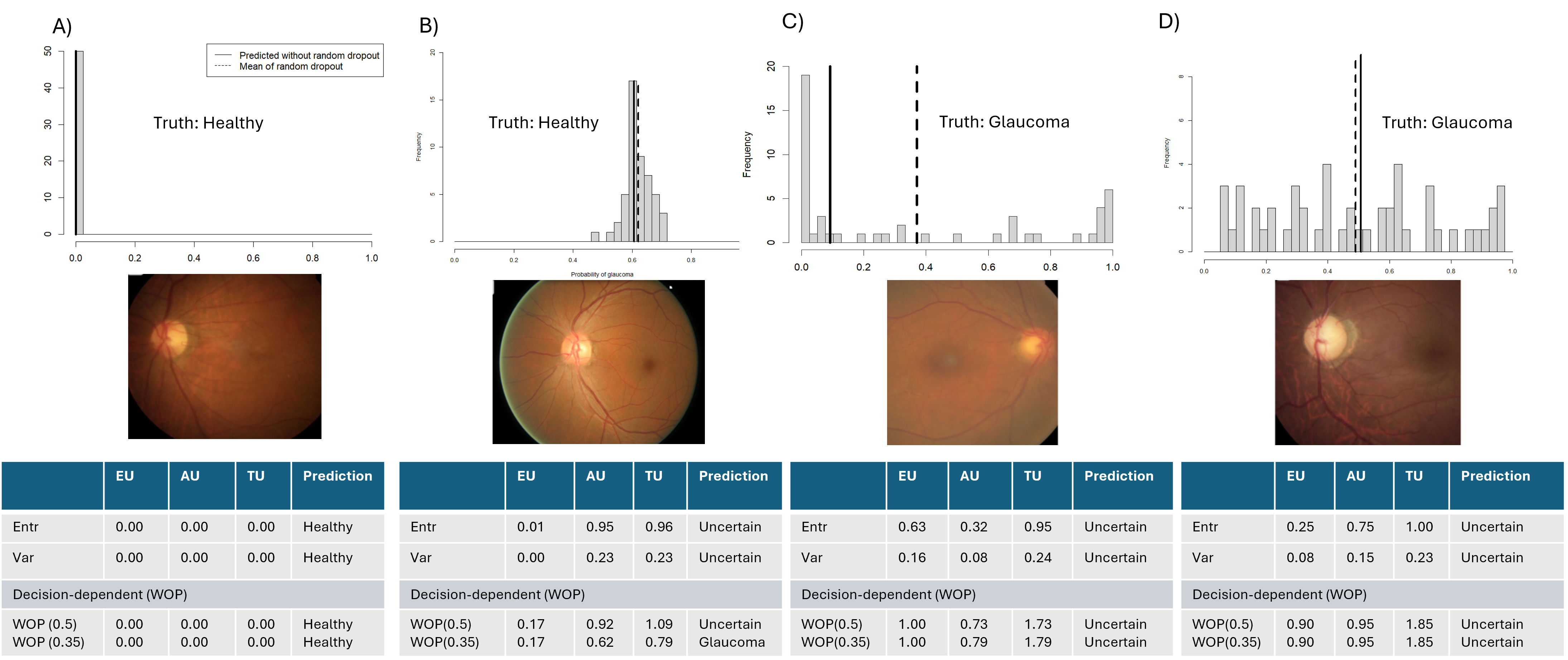}
\caption{Propagation of epistemic and aleatoric uncertainty to predictive risk – when ignoring the random effect of cluster - in a glaucoma study. Point estimates of predictive probability are insufficient to distinguish between aleatoric and epistemic uncertainty; the full predictive distribution of p is required. Shown are probability distributions obtained via random dropout inference for four representative retinal images (A–D) from a glaucoma detection task. Although mean predictions may appear similar, the distributions differ substantially in dispersion and decision threshold proximity (here we use decision thresholds of 0.5 and 0.35). Case A exhibits low EU and low AU, yielding a stable classification. Case B shows low EU but high AU, reflecting proximity to the decision threshold 0.5. Case C exhibits high EU with lower AU, indicating diffuse predictive spread. Case D shows both high EU and high AU, corresponding to high decision instability.}
\label{fig:fig2}
\end{figure*}

To provide further depth into the limitations of the point estimates of probability, we consider an example of glaucoma case detection from colour fundus retinal images using a convolutional neural network (Fig.~\ref{fig:fig2}). The model provides point estimates of the probability of glaucoma for four eyes. Eye A receives an estimated probability near 0, eye B 0.6, eye C 0.1, and eye D 0.5. If confidence were judged solely by distance from 0.5 or proximity to 0 or 1, Eyes A and C might both be interpreted as confident predictions. However, eye C corresponds to a glaucoma case despite its low predicted probability, and eye B may be interpreted as confident despite potential misclassification. 
This motivates consideration of the full predictive distribution of the estimated probability rather than relying solely on its mean.

\subsection{Computing the predictive distributions has challenges} 
In predictive classification models, uncertainty arises not only in the future outcome $Y$ but also in the probability assigned to that outcome. For a new subject with features $x_{\mathrm{new}}$, using training data $D$, the desire is to predict the risk
\begin{equation}
p = P(Y=1 \mid x_{\mathrm{new}},D).
\label{eq:prob}
\end{equation}

In many statistical and machine-learning frameworks, predictive uncertainty is obtained by integrating over parameter uncertainty. Let $\beta$ denote the parameter vector of the predictive model. The predictive distribution of the outcome can then be written as~\cite{Ghahramani2015, Mena2021}

\begin{equation}
P(y \mid x_{\mathrm{new}},D)
=
\int P(y \mid x_{\mathrm{new}},\beta)\,P(\beta \mid D)\,d\beta.
\label{eq:integ}
\end{equation}

This formulation has a simple interpretation: uncertainty about the model parameters $\beta$ induces uncertainty in the predicted outcome $Y$. When analytic approximations are available, the integral may be evaluated in closed form; more generally, it is approximated using sampling-based techniques such as bootstrap resampling or stochastic forward passes in neural networks~\cite{Gawlikowski2023}.

However, the marginalisation implicit in Eq.~[\ref{eq:integ}] operates at the level of the outcome distribution rather than at the level of the predictive probability itself. Although widely used, this parameter-integrated construction presents several structural challenges. First, the formulation conditions directly on the parameter vector $\beta$ and does not explicitly incorporate the relationship between $x_{\mathrm{new}}$ and the support of the training data. As a consequence, epistemic uncertainty may not adequately reflect the distance of a new observation from the training distribution. Second, evaluation of the predictive integral can become computationally demanding in high-dimensional models, particularly when stochastic integration methods such as Markov chain Monte Carlo are required~\cite{Hughes2017}. Third, and most importantly, the predictive distribution of the outcome marginalises over both parameter uncertainty and intrinsic outcome randomness. As a result, it does not distinguish between fundamentally different predictive situations that yield identical Bernoulli outcome distributions (ignorance vs inherent variability)~\cite{Dubois1996, Hullermeier2021} (see Methdos Section~\ref{sec:meth-two-cases}). Thus, various generalisations were proposed, such as imprecise probability~\cite{Walley1991}, evidence theory~\cite{Shafer1976,Smets1994}, and possibility theory~\cite{Dubois1998}. However, there is a need for a unified approach to tackle all challenges in a principled way.


\subsection{Predictive distributions are then used to derive uncertainty measures, but that has challenges} Once a predictive distribution has been obtained, it must be summarised into uncertainty metrics that enable comparison across predictions and support decision-making. A common strategy condenses the predictive distribution into scalar measures of dispersion.


Two widely used families of metrics are variance-based and entropy-based summaries. Variance-based approaches quantify outcome-level uncertainty through the Bernoulli variance $p(1-p)$ together with decompositions derived from predictive samples. Entropy provides an alternative summary that measures dispersion of the predictive distribution across its support~\cite{Gawlikowski2023, Hullermeier2021} (see also Methods~\ref{sec:methods-metrics}).

While these measures are widely used, they share several structural limitations. They do not explicitly incorporate the relationship between the predictive distribution and the decision threshold used for classification. Entropy is sensitive to the shift of the predictive distribution. The epistemic component of entropy is derived algebraically after marginalisation over the dichotomous outcome distribution, rather than being represented structurally within the generative model (see Methods Section~\ref{sec:methods-comparison}).


Mahalanobis distance has also been proposed as a measure of epistemic uncertainty in machine learning~\cite{vanAmersfoort2020}. As a distance from the training-data mean accounting for covariance structure, it provides an interpretable indicator of atypicality: larger distances correspond to greater epistemic uncertainty. However, Mahalanobis distance captures only the EU of the dichotomous outcome, thus providing an intuitive interpretation (full comparison in Methods Section~\ref{sec:methods-comparison}). 

A complementary approach to UQ is via predictive intervals~\cite{Gelman2013, Wasserman2004} of the predictive probability Eq.~[\ref{eq:prob}]. Under an imprecise theory, a decision is said to be dominant if it is preferred for all probability values within an admissible interval~\cite{Walley1991}. For continuous outcomes, predictive intervals involve Mahalanobis distance and provide quantification of EU and AU. For dichotomous outcomes, the predictive intervals provide EU only (see Methods Section~\ref{sec:methods-lin-and-logistic}). 

\begin{figure*}[t!]
\centering
\includegraphics[width=0.96\linewidth]{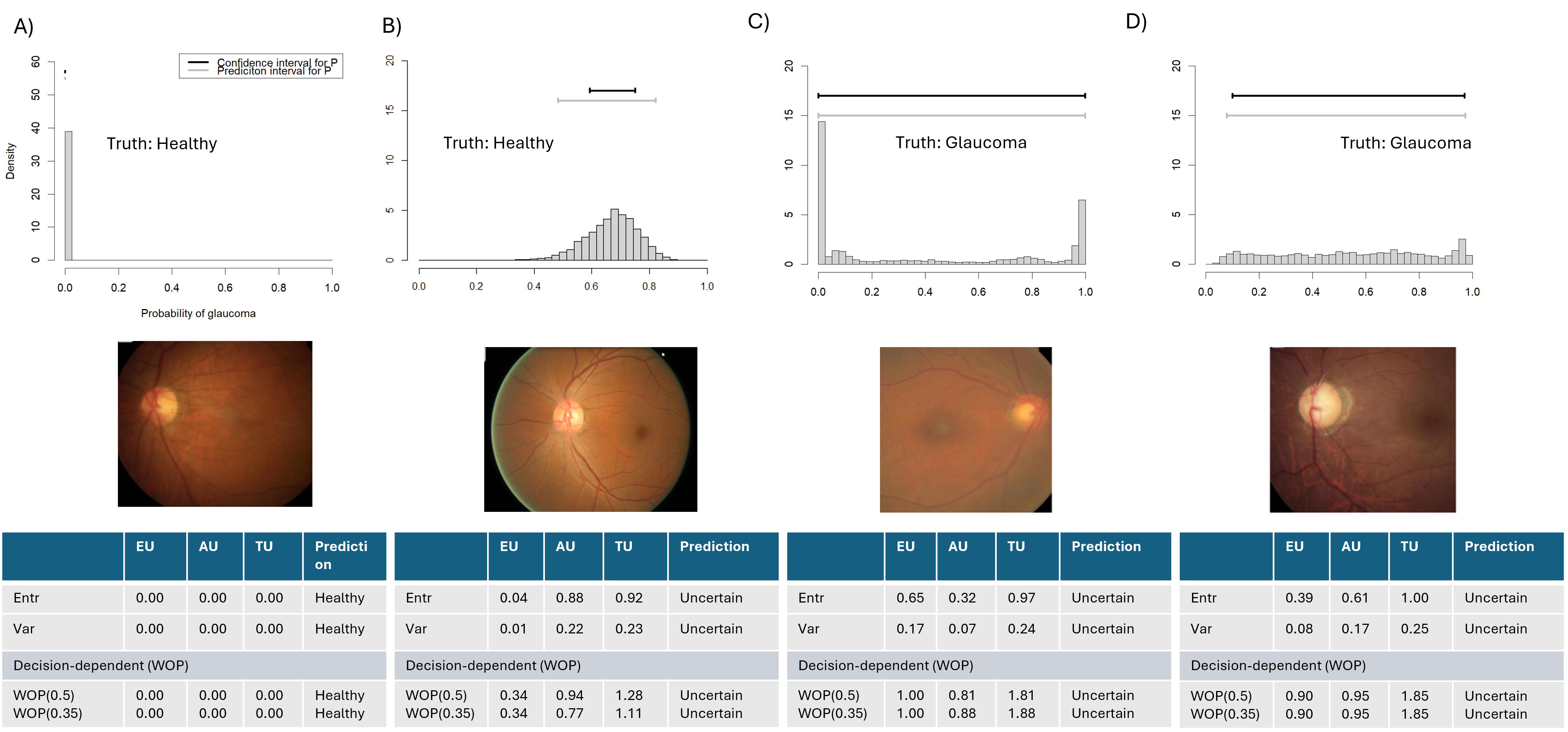}
\caption{Propagation of epistemic and aleatoric uncertainty to predictive risk – when accounting for the cluster's uncertainty - in glaucoma study. The clusters were the four origins of the dataset. Confidence intervals for $p$ (epistemic component for probability) and prediction intervals (total uncertainty for probability) are shown. The structural modification (here, random effect) alters the predictive distribution and consequently all uncertainty summaries. Entropy and variance reflect changes in dispersion, whereas WOP further translates these changes into threshold-dependent uncertainty metrics (AU, TU), the decision outcomes remain sensitive to the chosen threshold (here, we use thresholds of 0.5 and 0.35).}
\label{fig:fig4}
\end{figure*}

\subsection{Contributions} 
\begin{figure}
\centering
\includegraphics[width=.5\linewidth]{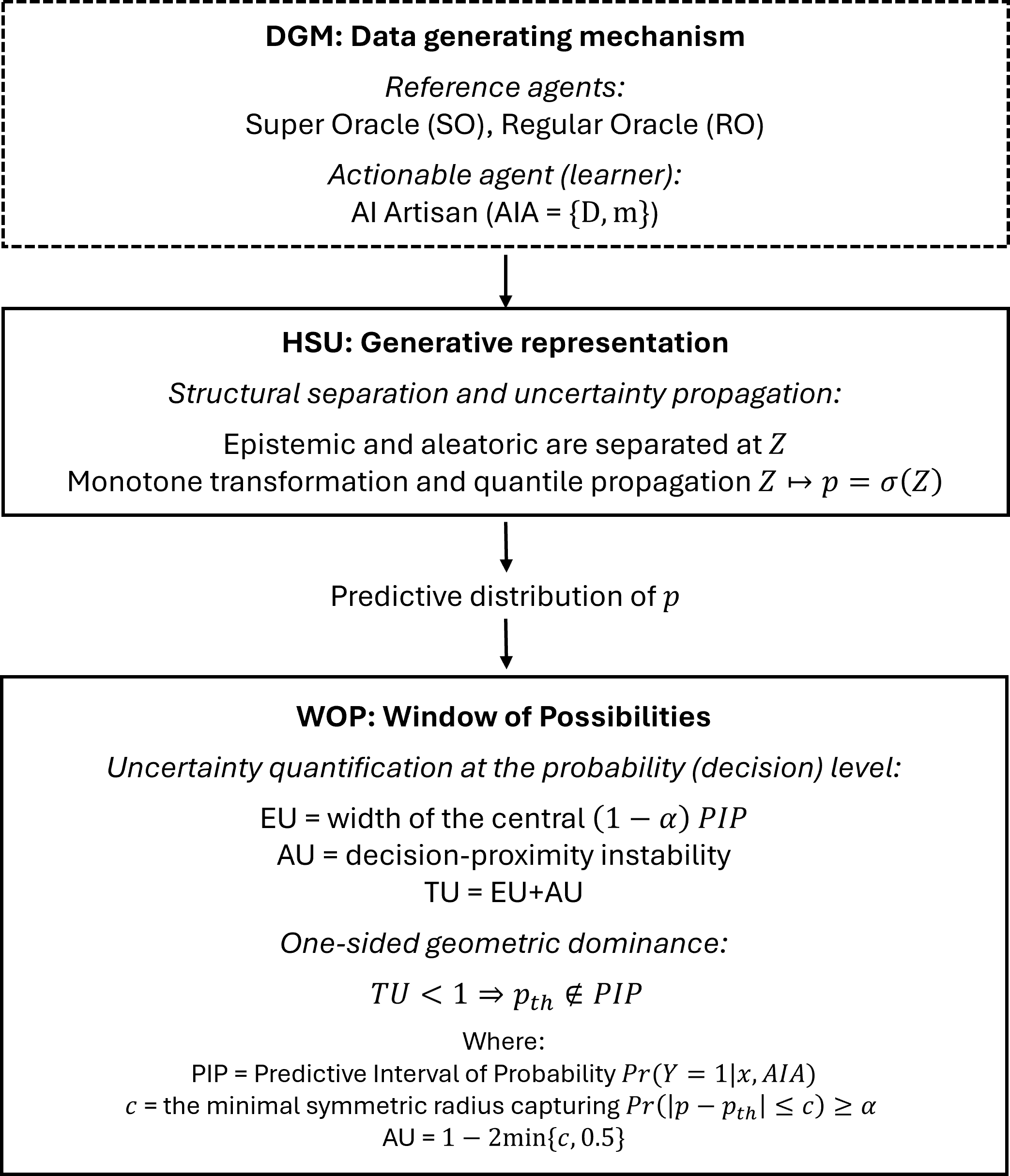}
\caption{Architecture of Hierarchical Structural Uncertainty (HSU) and threshold-aware prediction. The data-generating mechanism defines the ontological source of variability, while SO, RO, and AIA represent nested information states. HSU provides a generative representation in which epistemic and aleatoric variability are structurally separated and propagated to the probability scale, enabling threshold-aware quantification through WOP.}
\label{fig:fig7}
\end{figure}

Existing uncertainty quantification research has focused primarily on how uncertainty should be estimated; in this work, we address the complementary question of how uncertainty should be represented. We do this by introducing \emph{Hierarchical Structural Uncertainty} (HSU), a general framework that reorders how predictive uncertainty is represented and propagated, linking predictive distributions directly to decision instability. HSU formalises predictive uncertainty at the level of hierarchical model representation---and allows a random effect at the logit level---which then propagates to structural AU of probability (Fig.~\ref{fig:fig7}). Thus, HSU treats EU and AU as structurally distinct generative mechanisms, respectively arising from parameter uncertainty and latent stochastic components, and propagates them through the predictive model prior to classification. 



Within this framework, we distinguish three conceptual information states corresponding to nested levels of knowledge about the data-generating mechanism: the \emph{Super Oracle} (SO), the \emph{Regular Oracle} (RO), and the \emph{AI Artisan} (AIA). These states represent idealised observers with progressively limited access to the generative structure of the predictive system. The hierarchy provides a principled way to describe how uncertainty arises and propagates as knowledge about the system decreases, thereby clarifying the relationship between intrinsic variability and uncertainty introduced through model estimation.

HSU naturally provides a perspective of creating a threshold-aware UQ for thresholded predictive risk. We operationalise his perspective via the \emph{Window of Possibilities} (WOP) which characterises prediction instability by combining two quantities: the width of the predictive interval for the probability and its proximity to the decision threshold. While exhibiting similar uncertainty-flagging behaviour to dispersion-based summaries such as entropy or variance, WOP explicitly incorporates the decision threshold into uncertainty assessment and provides a natural mechanism for identifying predictions whose classification may change under plausible realisations of the predictive distribution.

Conceptually, this perspective reframes uncertainty quantification in classification from a problem of summarising outcome distributions to one of understanding how uncertainty propagates through predictive systems prior to decision making. By operating on the predictive distribution of the probability rather than the Bernoulli outcome distribution, HSU connects hierarchical statistical modelling with decision-aware predictive inference and provides a generative interpretation of predictive uncertainty that is compatible with both statistical and machine-learning approaches.

We illustrate the framework through simulations and real-world applications, including the prediction of conversion to mild cognitive impairment and the detection of glaucoma from retinal images. Across these examples, representing uncertainty at the level of the probability enables principled identification of predictions whose classification is unstable relative to the decision threshold.

\section{Results}\label{sec2}
The Results section develops the proposed framework in four stages. We first introduce Hierarchical Structural Uncertainty (HSU) as a general framework for representing uncertainty in predictive models arising from model structure, parameters and outcome variability before marginalisation to the predictive probability scale. We then derive the Window of Possibilities (WOP) as a decision-aware uncertainty quantification for thresholded predictions. Finally, we use simulations and biomedical examples to show how HSU and WOP distinguish uncertainty structures that may appear similar under conventional marginal summaries, but differ in their implications for decision stability.

\subsection{Hierarchical Structural Uncertainty}
\subsubsection{General hierarchical generative model}
To represent uncertainty at the level of model structure, we begin with a general hierarchical generative formulation. The framework explicitly represents both uncertainty arising from incomplete knowledge of model parameters and variability inherent to the data-generating process. This distinction forms the basis of Hierarchical Structural Uncertainty (HSU) and allows uncertainty to be represented before marginalisation into a predictive probability:

\begin{equation}
\begin{aligned}
Y_{ij} \mid x_{ij} &\sim \mathrm{Bernoulli}(p_{ij}), \\
p_{ij} &= \sigma(z_{ij}), \\
z_{ij} &= f(x_{ij}^{\top}\beta) + e_j, \\
e_j &\sim \mathcal{N}(0,\sigma_e^2),
\end{aligned}
\label{eq:hier_logit}
\end{equation}
where $\sigma(z)=1/(1+\exp(-z))$ denotes the sigmoid function. The corresponding marginal risk satisfies
\begin{equation}
P(Y=1\mid x)
=
\mathbb{E}_{e}\!\left[\sigma(\beta^{\top}x + e)\right].
\label{eq:marginal_risk}
\end{equation}

Here $Y_{ij}$ denotes the binary outcome for subject $i$ in cluster $j$, $x_{ij}$ the associated feature vector, $\beta$ a parameter vector, and $e_j$ a latent random effect representing cluster-level heterogeneity. The training data consist of observations $(x_{ij},Y_{ij})$ for $i=1,\dots,n_j$ and $j=1,\dots,J$.

Equation~(\ref{eq:hier_logit}) defines the hierarchical structural model underlying HSU. Predictive variability arises from two distinct sources: uncertainty in the parameter vector $\beta$, reflecting incomplete knowledge about the data-generation mechanism, and is therefore epistemic in nature. In contrast, the latent heterogeneity $e_j$ represents irreducible variation arising from unobserved factors at the cluster or representation level and is therefore aleatoric. The mapping $x\mapsto z$ may be linear or nonlinear and may include interactions or deep neural network representations.

Model Eq.~(\ref{eq:hier_logit}) describes a broad class of perdictive models in which outcomes are generated via a hierarchy of latent processes. It is an extension of a case where $f$ is linear i.e. of a hierarchical logistic random-effects model~\cite{Tjur1998,Li2011}. 
This extension serves two purposes. First, the random term provides a principled mechanism for modelling overdispersion in generalised linear models. Second, the formulation naturally extends to deep neural networks, where the final activation layer is sigmoid and the latent logit representation corresponds to $z_{ij}$. 
While substantial work has focused on uncertainty quantification for individual predictions in statistical and machine learning models~\cite{Hullermeier2021}; and variance decomposition in logistic and overdispersion models~\cite{Browne2005}, comparatively little attention has been devoted to preserving the hierarchical decomposition of uncertainty prior to marginalisation into a predictive probability.


The estimation (i.e. training) of Eq.~(\ref{eq:hier_logit}) can be carried out within the iterative reweighted least squares (IRLS) framework for generalized linear mixed models. In our implementation, estimation proceeds in two stages. First, a baseline predictive model is fitted without an explicit random-effect term, yielding latent logits z (e.g. from logistic regression, gradient boosting, or a neural network). Second, a mixed-effects model is used to estimate the variance of the latent random effect e, for example using standard mixed-model software in R. In this implementation, the stage-one logits are treated as fixed when estimating the random-effect variance; this is a computational approximation, and joint estimation of the predictive model and random-effect structure provides an alternative formulation. This two-stage procedure provides an explicit estimate of structural heterogeneity while remaining compatible with a broad range of statistical and machine-learning models.

\subsubsection{Probability concepts and information states in HSU}
The generative hierarchy in Eq.~(\ref{eq:hier_logit}) gives rise to distinct probability notions at the predictive level. To clarify how uncertainty propagates through predictive systems, we introduce three conceptual information states corresponding to nested levels of knowledge about the data-generating mechanism.

The \emph{Super Oracle (SO)} possesses complete knowledge of the generative mechanism, the parameter vector, the realised latent stochastic components and the realised dichotomous outcome value. The \emph{Regular Oracle (RO)} knows the true parameter values but not the realisation of latent stochastic variables and of the outcome. The \emph{AI Artisan (AIA)} represents the practical predictive system in which both model parameters and latent stochastic quantities are unknown and must be inferred from finite data.

This information states define a hierarchy of predictive uncertainty. The SO experiences no predictive uncertainty, the RO experiences uncertainty induced solely by latent stochastic variability, and the AIA must account for both parameter uncertainty and latent variability. Under HSU, predictive inference is therefore based on the probability distribution induced by the hierarchical model rather than on a single probability estimate.

For a new individual with feature vector $x_{\mathrm{new}}$, three distinct probability notions arise. First, the true latent probability
\begin{equation}
p_{\mathrm{new}}^{SO}
=
P(Y_{\mathrm{new}} = 1 \mid x_{\mathrm{new}}, \text{true DGM}),
\label{eq:prob_SO}
\end{equation}
is the Bernoulli parameter governing the data-generating mechanism (DGM). It depends on the realised latent effect and is therefore fixed but unknown; it is accessible only to the Super Oracle.

Second, the marginal model-based probability
\begin{equation}
p_{\mathrm{new}}^{RO}
=
\mathbb{E}_{e}\!\left[\sigma(x_{\mathrm{new}}^{\top}\beta + e)\right],
\label{eq:prob_RO}
\end{equation}
corresponds to the predictive risk under the true parameters averaged over latent heterogeneity. This quantity characterises the Regular Oracle, who knows the true parameter vector but not the realisation of the latent effect.

Third, the predictive probability
\begin{equation}
p_{\mathrm{new}}^{AIA}
=
\hat{p}_{\mathrm{new}}
\sim
P(\hat{p}_{new} \mid x_{\mathrm{new}}, D),
\label{eq:prob_AIA}
\end{equation}
is a random variable under finite data. It reflects both epistemic uncertainty arising from parameter estimation and propagated latent heterogeneity and is the quantity produced by the AIA.

The hierarchical propagation of epistemic and aleatoric uncertainty from the data-generating mechanism to the predictive distribution of the probability, and finally to thresholded decisions, is illustrated in Fig.~\ref{fig:fig7}.

These distinctions clarify that predictive uncertainty arises at the level of the probability $p$ before thresholding, motivating the threshold-aware uncertainty measures introduced in the next section.

\subsection{Threshold-Based Decisions}

\subsubsection{Thresholded Prediction}
Once the model Eq.~(\ref{eq:hier_logit}) is trained, the classification decisions can be obtained by thresholding the probability $p$ in Eqs.~(\ref{eq:prob_RO}) and (\ref{eq:prob_AIA}). Let
\begin{equation}
\widehat{Y}_{p_{th}} = \mathbf{1}\{p \ge p_{th}\},
\label{eq:thresholded}
\end{equation}
where $p_{th}\in(0,1)$ is a user-specified decision threshold. This operation transforms a continuous predictive probability into a binary decision and is ubiquitous in classification, risk stratification, screening, and treatment allocation.

Because $p$ is uncertain under HSU, the induced prediction $\widehat{Y}_{p_{th}}$ is also uncertain. Under HSU, however, the predictive probability $p$ is itself uncertain because it arises from a hierarchy of latent sources of variability. Consequently, the thresholded label is stable only when the plausible values of $p$ remain on one side of $p_{th}$, and unstable when plausible values of $p$ occur on both sides of the threshold.

\subsubsection{Uncertainty Propagation in HSU and Predictive Intervals}
Having specified the hierarchical model underlying HSU, we now formalise how structural uncertainty propagates through the nonlinear link function and interacts with the threshold operator. Uncertainty originates at distinct generative levels—parameter variability and latent heterogeneity—and combines at the logit scale before being transformed to the probability scale via the link function. This transformation is nonlinear, so variability at the latent level does not translate linearly to variability in predicted risk. Moreover, binary prediction is obtained by thresholding the predicted probability, introducing an additional nonlinearity that determines how uncertainty affects the final label. Accordingly, uncertainty must be evaluated not only in terms of dispersion of the predictive probability but also in terms of its interaction with the threshold operator. 

We adopt a quantile-based framework to propagate uncertainty in Eq.~(\ref{eq:thresholded}) for a new observation $x_{\mathrm{new}}$ within the support of the training distribution. Under HSU, uncertainty in the latent logit $Z$ arises from two sources: aleatoric variability due to the random effect and epistemic variability due to parameter estimation. AU is characterised during training via estimation of the random-effect variance $\sigma_e^2$. EU is obtained from the predictive distribution of the fitted logit $\bar{z}_{\mathrm{new}}$, estimated for example via bootstrap or stochastic approximations such as dropout at test time. Under the HSU model, $ \hat{z}_{\mathrm{new}} = \bar{z}_{\mathrm{new}} + e$, $e \sim \mathcal{N}(0, \sigma_e^2), $ so that $\hat{z}_{\mathrm{new}}$ is normally distributed.

Propagation proceeds from the latent logit scale to the predictive probability and underpins the WOP construction:

\paragraph*{Step 1. UQ of $Z$}
The central predictive interval is
\begin{equation}
\mathrm{CIZ}
=
\left[
\bar{z}_{\mathrm{new}} - 1.96\, s_{z,\mathrm{new}},
\;
\bar{z}_{\mathrm{new}} + 1.96\, s_{z,\mathrm{new}}
\right].
\label{eq:ciz}
\end{equation}

Combining epistemic and aleatoric components yields
\begin{align}
\mathrm{PIZ} =
&
\bigl[
\bar{z}_{\mathrm{new}}
- 1.96 \sqrt{s_{z,\mathrm{new}}^2 + s_e^2},\nonumber \\
& \quad
\bar{z}_{\mathrm{new}}
+ 1.96 \sqrt{s_{z,\mathrm{new}}^2 + s_e^2}
\bigr].
\label{eq:piz}
\end{align}

\paragraph*{Step 2. Uncertainty propagation to probability scale $p$}
Uncertainty is propagated via the sigmoid transformation $\sigma(\cdot)$
\begin{align}
\mathrm{CIP}
&=
\left[
\sigma(\mathrm{CIZ}_{LL}),
\;
\sigma(\mathrm{CIZ}_{UL})
\right],
\\
\mathrm{PIP}
&=
\left[
\sigma(\mathrm{PIZ}_{LL}),
\;
\sigma(\mathrm{PIZ}_{UL})
\right].
\end{align}

These intervals define uncertainty on the predictive probability scale. In particular, $\mathrm{CIP}$ captures epistemic dispersion, while $\mathrm{PIP}$ captures total predictive uncertainty. For the model Eq.~(\ref{eq:hier_logit}), if $\sigma_e^2 = 0$ then there is no random effect and so $\mathrm{PIZ} = \mathrm{CIZ}$ and $\mathrm{PIP} = \mathrm{CIP}$.

\paragraph*{Step 3. Uncertainty propagation to the thresholded prediction} 
We propose EU and AU of the thresholded prediction of AIA as follows
\begin{equation}
EU(\widehat{Y}_{p_{th}}\mid x_{new},\mathrm{AIA}) = \operatorname{Width}(PIP),
\label{eq:eu_th}
\end{equation}
\begin{equation}
AU(\widehat{Y}_{p_{th}}\mid x_{new},\mathrm{AIA}) = 1-2\min\{0.5,c\},
\label{eq:au_th}
\end{equation}
where $c$ is a threshold proximity
\begin{equation}
c = \inf\{c\ge 0: \Pr(|p-p_{th}|\le c)\ge \alpha\},
\end{equation}
and $\alpha$ is one minus the coverage of the predictive interval. The total instability of the thresholded prediction is defined additively,
\begin{equation}
\begin{aligned}
TU(\widehat{Y}_{p_{th}}\mid x_{new},\mathrm{AIA}) & = \\
EU(\widehat{Y}_{p_{th}}\mid x_{new},&\mathrm{AIA}) + AU(\widehat{Y}_{p_{th}}\mid x_{new},\mathrm{AIA}).
\end{aligned}
\label{eq:tu_th}
\end{equation}
Further details of the propagation and UQ calculations are expressed in a pseudo-code algorithm of AIA in the Section Methods~\ref{sec:methods-algorithm}.

The practical significance of uncertainty therefore depends not only on how much uncertainty is present, but also on where that uncertainty is situated relative to the decision threshold. Predictions with large uncertainty may still yield stable decisions when all plausible values remain on the same side of the threshold, whereas small amounts of uncertainty can become decision-critical when the threshold lies within the corresponding range of plausible outcomes. This suggests that uncertainty should be characterised not solely in probabilistic terms but also through its relationship to the decision boundary. The Window of Possibilities introduced next formalises this idea.

\subsection{Window of Possibilities (WOP)}
Standard uncertainty decompositions distinguish epistemic, aleatoric, and total uncertainty, but these quantities are usually defined independently of the decision threshold. As a result, they describe the magnitude and source of uncertainty, but not its decision relevance. For threshold-based decisions, this distinction is critical: the same epistemic or aleatoric uncertainty may have different consequences depending on whether the predictive interval lies far from, close to, or across the threshold. We therefore define the Window of Possibilities (WOP) as a threshold-aware representation of predictive uncertainty that retains the hierarchical decomposition into epistemic, aleatoric, and threshold uncertainty while explicitly relating this decomposition to decision stability.

We call the resulting triple $\{EU,AU,TU\}$ from Eqs.~(\ref{eq:eu_th}), (\ref{eq:au_th}), (\ref{eq:tu_th}) the \emph{Window of Possibilities} (WOP)
\begin{equation}
    WOP=\{EU, AU, TU\},
\end{equation}
where $EU\in[0,1]$, $AU\in[0,1]$ and $TU\in[0,2]$. For the Regular Oracle, the predictive distribution of the probability arises solely from structural variability (i.e. random effect). The same EU, AU, and WOP criteria can be applied to the predictive distribution of $p$ derived by the RO (Fig.~\ref{fig:fig5}).

\subsubsection{Relationship to Classical Uncertainty Decomposition: Linear Regression}

Classical linear regression provides a well-established example of separating epistemic and aleatoric uncertainty through an additive variance decomposition. Consider the prediction of a new observation,
\begin{equation}
Z_{\mathrm{new}} =
X_{\mathrm{new}}^\top\beta+\varepsilon_{\mathrm{new}},
\qquad
\varepsilon_{\mathrm{new}}\sim N(0,\sigma_e^2),
\end{equation}
where uncertainty in the estimated regression coefficients contributes to epistemic uncertainty, while the residual variance represents aleatoric uncertainty. Under the classical linear regression assumptions, the estimation error in the fitted conditional mean and the residual error of a new observation are independent. Consequently, the variance of the prediction error decomposes additively:
\begin{equation}
\begin{aligned}
\operatorname{Var}(Z_{\mathrm{new}}-\widehat{Z}_{\mathrm{new}})
={}&
\operatorname{Var}(\widehat{Z}_{\mathrm{new}}-
X_{\mathrm{new}}^\top\beta)
+\sigma_e^2.
\end{aligned}
\end{equation}

For normally distributed regression errors, the corresponding 95\% confidence and prediction intervals are obtained using the Student's $t$ critical value, $t^*=t_{n-p,\,0.975}$, where $p$ denotes the number of estimated regression coefficients. Let $CI_Z$ denote the confidence interval for the conditional mean and $PI_Z$ the prediction interval for a new observation. We define the epistemic, aleatoric, and total uncertainty contributions on a squared interval half-width scale as
\begin{equation}
\begin{aligned}
EU(Z) &= \left(\frac{\operatorname{Width}(CI_Z)}{2}\right)^2,\\
AU(Z) &= (t^*)^2s_e^2,\\
TU(Z) &= \left(\frac{\operatorname{Width}(PI_Z)}{2}\right)^2,
\end{aligned}
\end{equation}
where $s_e^2$ is the estimated residual variance. The classical variance decomposition therefore gives
\begin{equation}
EU(Z)+AU(Z)=TU(Z).
\tag{18}
\end{equation}

This example illustrates how conventional uncertainty quantification commonly represents epistemic and aleatoric contributions through moment-based summaries, particularly estimated variances. Although these provide useful measures of dispersion, they do not, in general, fully characterise the underlying uncertainty distributions. In particular, distributions with identical first and second moments may differ substantially in their shape, asymmetry and tail behaviour, potentially leading to different probabilities in regions relevant to subsequent decisions. Under the Gaussian assumptions of classical linear regression, the mean and variance fully characterise the corresponding normal distributions. However, this property does not extend to general predictive distributions, nor does it follow simply from increasing sample size.

The distinction is particularly relevant for predictive models in which uncertainty arises from multiple hierarchical sources and the resulting predictive distribution may be non-normal, skewed or multimodal. In such settings, reducing epistemic and aleatoric uncertainty to their respective moment-based summaries can conceal important distributional information. HSU addresses this limitation by preserving the hierarchical representation of uncertainty before marginalisation, allowing the resulting predictive distribution and its implications for threshold-based decisions to be examined directly.

\subsubsection{Properties of WOP and Relation to Classical UQ Metrics}
Under the normal approximation, and if we set $EU(Z)=Width(CIZ)$, $AU(Z)=(1.96 s_e)^2$, $TU(Z)=Width(PIZ)$ then
\begin{equation}
\left(\frac{EU(Z)}{2}\right)^2 +
\left(\frac{AU(Z)}{2}\right)^2
=
\left(\frac{TU(Z)}{2}\right)^2,
\end{equation}
i.e. this relationship parallels variance decomposition in linear regression models.

The WOP admits an important structural property:
\begin{equation}
TU(\widehat{Y}_{p_{th}}\mid x_{new},\mathrm{AIA}) < 1 \implies p_{th}\notin PIP.
\end{equation}
Equivalently,
\begin{equation}
p_{th}\in PIP \implies TU(\widehat{Y}_{p_{th}}\mid x_{new},\mathrm{AIA}) \ge 1.
\end{equation}
Thus $TU=1$ defines a natural stability threshold for decision-aware prediction.

The proposed UQ propagation strategy avoids Markov chain Monte Carlo (MCMC) sampling and can be implemented using closed-form expressions when normal approximations hold. Alternatively, predictive distributions may be obtained via Monte Carlo sampling of z and transformed to $p$, yielding equivalent quantile-based summaries. 

One of the regularity conditions is that the estimation of the random effects of Eq.~(\ref{eq:hier_logit}) is iterated fully and via the correct maximisation method. The second condition is that the model is correctly specified. Formally, this was proved for logistic regression with random intercept~\cite{Shall1991}, \cite{Breslow1993}, \cite{Liang1986} and \cite{Prentice1988}. Such a method of point probability estimation is called Monte Carlo integration. 

The proposed UQ propagation is principal, as it allows existing robustification strategies. For example, if $x_{new}$ lies outside the support of the training distribution, the normality of $z_{new}$ may fail. The predictive distribution may become skewed or multimodal, as illustrated in Fig.~(\ref{fig:fig4}C, D). In such cases, closed-form expressions Eqs.~(\ref{eq:ciz}) and (\ref{eq:piz}) are replaced by empirical quantiles (see  Algorithm 1, Section Methods~\ref{sec:methods-algorithm}). 

Interval-based summaries are standard in statistical inference, where confidence intervals represent epistemic uncertainty and predictive intervals represent total uncertainty. In classification, however, interval summaries are rarely linked explicitly to the decision threshold. WOP makes this connection explicit by combining interval width and threshold proximity within a single decision-aware representation.

While dispersion-based summaries such as entropy or variance provide useful global measures of predictive spread, they do not explicitly encode the relationship between the predictive interval and the decision boundary. WOP retains similar uncertainty-flagging behaviour while providing a natural thresholding mechanism and direct interpretation in terms of prediction stability.

\begin{figure}[t!]
\centering
\includegraphics[width=0.85\linewidth]{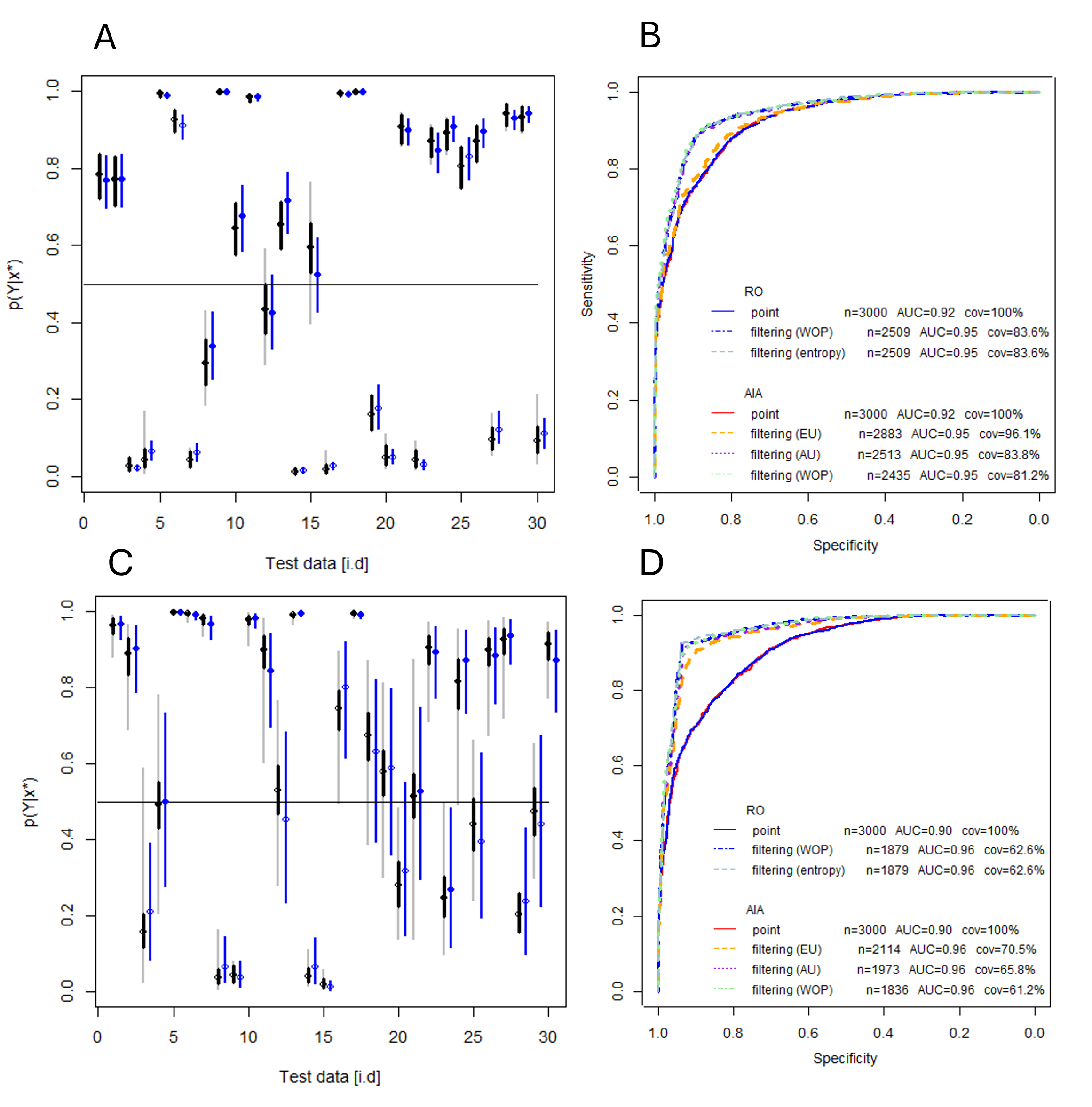}
\caption{HSU and decision-aware uncertainty filtering improve predictive discrimination, in simulations. Training datasets were simulated repeatedly (3,000 times) from a hierarchical logistic model. In each replicate, a training sample was generated (n=800), with 8 clusters, and normally distributed random intercepts (with sd=0.2 in the top row and 0.5 in the bottom row), then the model was fitted, and a prediction was obtained for one independent test observation. (A, C) Predictive probability intervals for the first 30 simulated test observations. Points represent predicted probabilities of Y=1; vertical lines denote intervals derived from the predictive distribution of the probability. Blue intervals correspond to the RO, which assumes known model parameters, whereas black and grey intervals correspond to the AIA, which propagates parameter uncertainty. The horizontal line indicates the decision threshold. (B,D) ROC curves aggregated over the simulation replicates. Filtering predictions using uncertainty measures derived from the predictive distribution improves discrimination relative to point prediction alone. For RO, filtering is derived from the predictive distribution of the probability induced by structural variability, whereas for AIA, the predictive distribution additionally incorporates parameter uncertainty. Filtering based on EU, AU, or the Window of Possibilities (WOP) yields improved discrimination, with WOP providing a decision-aware formulation that explicitly accounts for the proximity of the predictive distribution to the decision threshold.
}
\label{fig:fig5}
\end{figure}

\subsection{Illustrative Simulations}

To illustrate how predictive distributions inform decision stability and discrimination, we conducted repeated simulations from a hierarchical logistic model Eq.~(\ref{eq:hier_logit}). Models corresponding to the RO and the AIA were fitted to the training data, and a prediction was obtained for one independently generated test observation (Fig.~\ref{fig:fig5}).

\begin{figure}[t!]
\centering
\includegraphics[width=13cm,height=11cm]{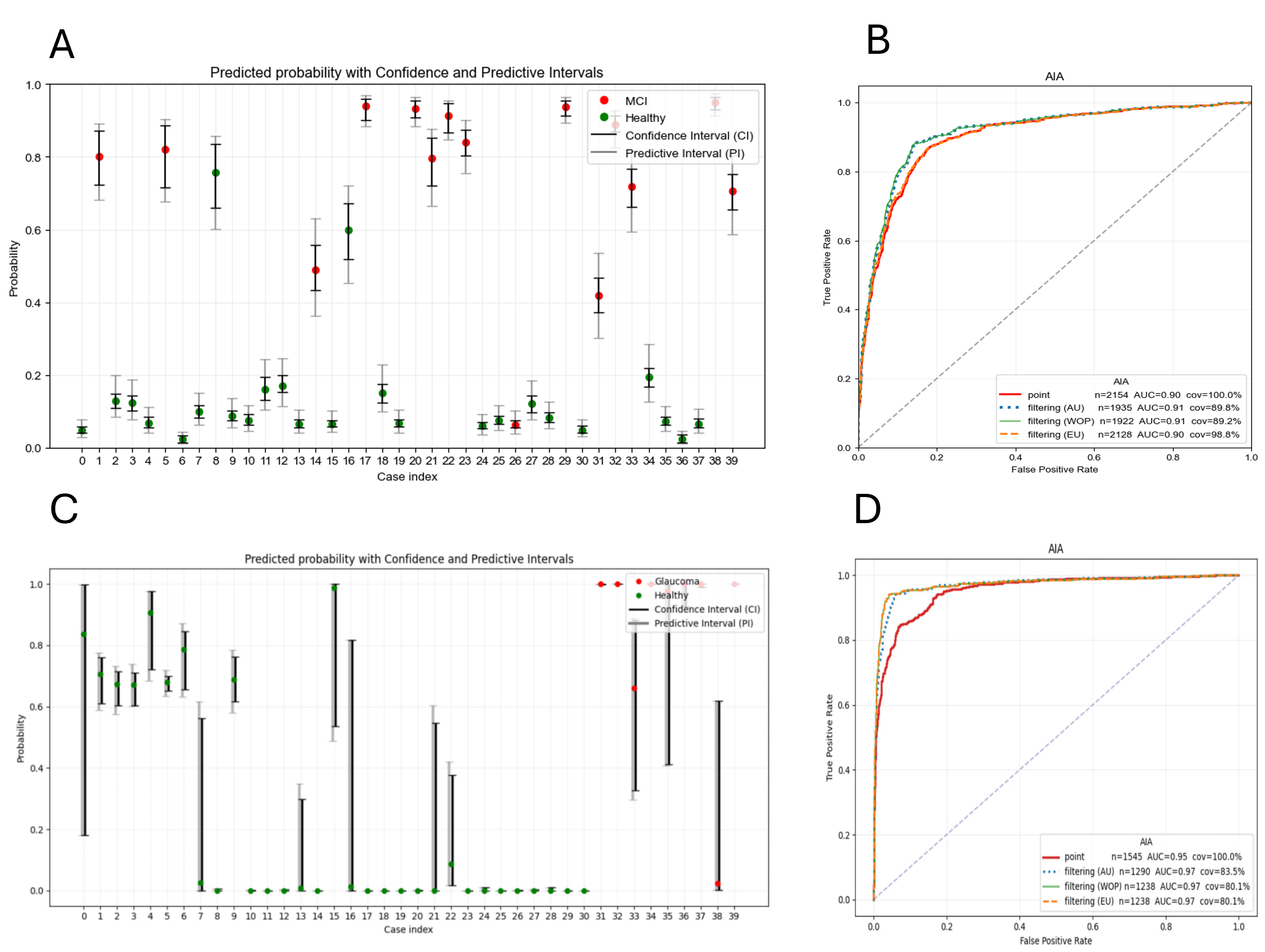}
\caption{Hierarchical structural uncertainty (HSU) separates epistemic and aleatoric uncertainty and enables decision-aware filtering based on predictive intervals in real clinical prediction tasks. Two use cases are presented. Panels (A,B) show the prediction of conversion to mild cognitive impairment (MCI) within four years using the Alzheimer’s dataset, while panels (C,D) show the prediction of glaucoma from colour fundus photographs of the retina. (A,C) Each point represents the predicted probability of disease for an individual subject or eye. Vertical bars show uncertainty intervals derived from the predictive distribution: confidence intervals (black) represent epistemic uncertainty, whereas predictive intervals (grey) incorporate both epistemic and aleatoric components. EU corresponds to the width of the predictive interval, whereas AU reflects whether the predictive interval crosses the decision threshold. Predictions whose intervals contain the decision threshold are therefore considered decision-unstable. The decision threshold corresponds to disease prevalence in the MCI study (0.335) and to a clinical threshold in the glaucoma study (0.7). Predictions with the largest uncertainty can be identified using EU/AU-based filtering, corresponding to predictive intervals that cross the decision threshold. (B,D) ROC curves compare standard point prediction with uncertainty-aware filtering based on predictive interval properties.}
\label{fig:fig6}
\end{figure}

Larger random effect noise reflected into wider prediction intervals of RO (blue bars, Fig.~\ref{fig:fig5}C) and of AIA (grey bars, Fig.~\ref{fig:fig6}C). Filtering predictions using uncertainty measures improved the predictive discrimination (Fig.~\ref{fig:fig5}B,D). Point predictions from the RO and the AIA exhibited similar discrimination, indicating that incorporating parameter uncertainty had little effect on the rank ordering of predicted risks in this setting. Filtering predictions based on uncertainty substantially improved discrimination relative to point prediction alone. Across both RO and AIA, filtering based on entropy, EU, AU, or the WOP produced higher AUC values while retaining a large proportion of predictions. Increasing the variance of the random effect resulted in wider predictive intervals, a large increase in ROC and a larger fraction of predictions being identified as uncertain, reflecting greater structural variability in the data-generating process. The WOP filtered accuracy is the same as the entropy filtered accuracy (Fig.~\ref{fig:fig5}, B,D) with WOP filtering out about 1.5\% more subjects. 

\subsection{Biomedical Applications}

\subsubsection{Prediction of conversion to mild cognitive impairment}
We considered the prediction of conversion to mild cognitive impairment (MCI) within four years using data from the National Alzheimer's Coordinating Centre~\cite{Beekly2004NACC}. A hierarchical logistic model was fitted to Eq.~(\ref{eq:hier_logit}), with the random effect reflecting the "Independence" of the individual: 1) Able to live independently, 2) Requires some assistance with complex activities, 3) Requires some assistance with basic activities and 4) Completely dependent. The EU was emulated via bootstrap. 

Predictive intervals for the probability of conversion to MCI showed small widths, mostly below 0.3 (Fig.~\ref{fig:fig6}A), suggesting small EU. Uncertainty-informed prediction improved AUC relative to point prediction alone, when filtering predictions whose predictive intervals crossed the prevalence threshold, i.e. when high AU (Fig.~\ref{fig:fig6}B). Details of the datasets, data preprocessing, model training, bootstrap, and calibration are in Section Methods~\ref{sec:methods-datasets}.

\subsubsection{Glaucoma detection from retinal images} \label{sec:methoda-glauc}
We next considered glaucoma case detection from colour fundus images using datasets RIM-ONE~\cite{Fumero2011}, ORIGA~\cite{Zhang2010}, DRISHTI~\cite{Sivaswamy2014} and LAG~\cite{Li2019}. A hierarchical model was trained Eq.~(\ref{eq:hier_logit}), encompassing a convolutional neural network with a random effect, and the EU was emulated via random dropout at the inference stage. The random effect was applied across four datasets, each from a different region of the world.

Some prediction intervals for the probability of glaucoma showed large widths, well above the 0.3-width threshold (black bars, Fig.~\ref{fig:fig6}A), mainly due to large EU (black bars). Thus, filtering eyes with high EU improved diagnostic discrimination relative to standard point prediction (Fig.~\ref{fig:fig6}D). Further filtering with respect to AU did not improve the ROC much. The details about datasets, processing and calculations are in Section Methods~\ref{sec:methods-datasets}.

\subsubsection{Pixel-wise vessel segmentation}

The third use case considered pixel-wise segmentation of retinal blood vessels from the FIVES dataset~\cite{Jin2022}, using a convolutional neural network with Monte Carlo dropout. The model did not include hierarchical random effects, so uncertainty in the predictive probability arose from model uncertainty captured through the Monte Carlo dropout. No post-hoc calibration was applied because such calibration is not performed in these studies. This real -world application was chosen to illustrate that HSU's ideas of uncertainty propagation can be used when a random effect is not a part of the model.

Evaluating segmentation accuracy only on pixels satisfying uncertainty criteria improved DICE and intersection-over-union relative to using all pixels (Table~\ref{tab:ml}). When all pixels were considered, the DICE score was 78.9 and IOU = 64.6. Restricting evaluation to pixels with low EU improved performance modestly while retaining 82\% of pixels. Filtering based on AU yielded a larger improvement in segmentation accuracy (DICE = 84.1, IOU = 72.6) while retaining 95\% of pixels. The details about the dataset, preprocessing and calculations are in  Section Methods~\ref{sec:methods-datasets}.

\begin{table}[t!]
\centering
\caption{Uncertainty quantification using predictive intervals in pixel-wise blood vessel segmentation on the FIVES retinal dataset}
\label{tab:ml}

\begin{tabular}{lrrr}
Scenario & N pixels & DICE & IOU \\
\midrule
1. Raw              & 65,536 & 78.9 & 64.6 \\
2. Filtering (EU)   & 53,912 & 79.6 & 66.2 \\
3. Filtering (AU)   & 62,205 & 84.1 & 72.6 \\
4. Filtering (WOP)  & 53,126 & 84.7 & 72.9 \\
\bottomrule
\end{tabular}

\par\smallskip
\begin{minipage}{\linewidth}
\footnotesize
Raw results are computed over all pixels. For each pixel, EU was
defined through the width of the predictive interval of the
probability, while AU captured the proximity of the predictive
distribution to the decision threshold. Subsequent rows report
performance after filtering predictions using uncertainty criteria
derived from the predictive distribution. The probability decision
threshold used is 0.5.
\end{minipage}

\end{table}

\subsubsection{Comparison of entropy, variance and WOP}\label{sec:comparison of entropy with others}
Figure~\ref{fig:fig4} illustrates that entropy, variance and WOP can produce different assessments of uncertainty despite being derived from the same predictive distributions. For Eyes A and B, all three measures broadly agree on the uncertainty ranking, identifying Eye A as certain and Eye B as more uncertain. However, important differences emerge in Eyes C and D, where the measures no longer provide consistent interpretations.

Eye C exhibits a U-shaped predictive distribution typical for OODs (i.e. outliers), thus high values of EU are expected to be seen. Entropy, variance and WOP correctly conclude uncertain prediction, with TU reaching almost the maximum values, while all metrics suggest EU$>$AU. However, Entropy and Variance suggest only a moderately high EU. WOPs value of EU is at the maximal value of 1, better reflecting the spread of the predicted probabilities.  

Eye D exhibits roughly a uniform predictive distribution, thus high EU values are expected, but smaller than for Eye C; also, high AU is expected, but larger than for Eye C. Entropy, variance and WOP correctly conclude an uncertain prediction with TU reaching high values, and correctly concluding that EU$<$AU. However, entropy and variance suggest that AU is twice as much as EU, while  WOP suggest that AU is only slightly larger than the EU. 

Across all four cases, entropy and variance consistently reflect the overall level of uncertainty; however, their decomposition into epistemic and aleatoric components differs from that obtained with WOP. This reflects the fact that entropy and variance define epistemic and aleatoric components through algebraic decompositions of uncertainty after marginalisation to the outcome $Y$, whereas WOP remains linked to the HSU representation and therefore retains the distinction between epistemic and aleatoric uncertainty while simultaneously evaluating their implications for threshold-based decisions (see also the qualitative analysis in Table~\ref{tab:metric-comparison}).

\section{Discussion}

This work introduces a general framework for uncertainty representation in predictive models
(Fig.~\ref{fig:fig7}), shifting the focus from point probability estimates to predictive distributions and their structural decomposition. By formalising three conceptual information states—the Super Oracle, Regular Oracle, and AI Artisan—we clarify how uncertainty arises from both knowledge limitations and intrinsic variability, and how these sources propagate through predictive systems. This perspective extends existing approaches to uncertainty quantification in machine learning and statistics, where predictive uncertainty is typically derived through Bayesian posterior inference, ensemble methods, or stochastic approximations such as Monte Carlo dropout~\cite{Gal2016, Lakshminarayanan2017, Gawlikowski2023}. This enables the underlying uncertainty structure to remain explicit rather than being collapsed into a single marginal predictive distribution.

Uncertainty propagation in HSU is formulated at the level of personalised logits rather than marginal outcome distributions. This contrasts with standard predictive inference, where uncertainty is typically expressed at the level of the dichotomous outcome or through posterior predictive distributions~\cite{Gelman2013}. By modelling uncertainty prior to marginalisation, HSU retains structural information that is otherwise lost, addressing limitations noted in the literature on epistemic and aleatoric uncertainty decomposition~\cite{Kendall2017, Hullermeier2021}. Under standard regularity conditions, the resulting predictive probabilities exhibit appropriate calibration properties, consistent with established results in probabilistic prediction~\cite{Gneiting2007}.

On the probability scale, the Window of Possibilities (WOP) provides a threshold-aware representation of predictive uncertainty defined by the predictive interval (EU), threshold proximity (AU), and their aggregate (TU). Unlike variance- or entropy-based summaries, which characterise dispersion of predictive distributions~\cite{Shannon1948, DeGroot2004}, WOP explicitly incorporates the geometry of the predictive distribution relative to the probability decision boundary. This connects uncertainty quantification to decision-theoretic concepts, including dominance and admissibility, which are central in the theory of imprecise probabilities and robust decision-making~\cite{Walley1991}. In particular, WOP distinguishes between uncertainty arising from broad dispersion and uncertainty driven by proximity to the threshold, enabling a direct interpretation in terms of decision stability.

The framework is broadly applicable across model classes, including logistic regression, generalised linear mixed models, and deep neural networks. Its implementation is compatible with standard uncertainty estimation techniques such as bootstrap, Monte Carlo dropout~\cite{Gal2016}, and Bayesian approximations, and extends naturally to architectures incorporating latent representations. By operating at the level of the predictive distribution of the probability, HSU preserves structural information that is lost under outcome-level marginalisation, complementing existing approaches to uncertainty-aware learning.

Simulation experiments and empirical studies demonstrate that accounting for structural uncertainty improves interpretability and robustness in applied settings. These findings are consistent with recent work highlighting the importance of separating epistemic and aleatoric uncertainty in safety-critical applications, including medical diagnosis and autonomous systems~\cite{Kendall2017, Gawlikowski2023}. In particular, the ability to identify decision-unstable predictions aligns with emerging approaches to selective prediction and uncertainty-based abstention~\cite{Chow1970, Herbei2006}, but it differs in that HSU explains structurally why the decision is unstable. This framework opens a path toward decision-aware active learning, in which data acquisition is guided by the structural components of predictive uncertainty.

Several challenges remain. The identification of hierarchical uncertainty components depends on data structure, and in settings without replication, epistemic and aleatoric contributions may not be fully separable. This reflects fundamental limitations in distinguishing uncertainty sources, as discussed in statistical and machine learning literature~\cite{Hullermeier2021}. Moreover, translating predictive distributions into operational decision rules requires careful consideration of application-specific thresholds and costs, consistent with classical decision theory~\cite{Berger1985}. Future work will explore extensions to distributionally robust learning, multimodal data integration, sequential decision-making; and decision-aware active learning, in which data acquisition is guided by the structural components of predictive uncertainty.




We introduced Hierarchical Structural Uncertainty (HSU), a framework that represents predictive uncertainty at the level of hierarchical model structure and preserves its decomposition prior to marginalisation. Building on this representation, the Window of Possibilities (WOP) links uncertainty to threshold-based decisions through the concept of decision stability. Together, these contributions provide a foundation for decision-aware uncertainty representation that is applicable across statistical and machine-learning models. By connecting generative structure with the reliability of predictive decisions, HSU offers a new perspective on uncertainty that may support the development of more transparent and trustworthy AI systems.

\section{Methods}\label{sec:methods}
The Methods section defines the mathematical and computational basis of Hierarchical Structural Uncertainty (HSU) and the Window of Possibilities (WOP). We first introduce two illustrative cases that show why representing uncertainty before marginalisation is necessary. We then define the conventional uncertainty metrics used as comparators, including variance- and entropy-based summaries. Next, we describe linear and logistic regression as reference settings for continuous and binary outcomes, before presenting the algorithm used to estimate HSU components, propagate uncertainty to the predictive probability scale, and construct WOP for threshold-based decisions. Finally, we provide a methodological comparison of conventional uncertainty summaries and the WOP framework.

\subsection{Two cases} \label{sec:meth-two-cases}
We first illustrate the need to represent uncertainty before marginalisation. The two cases below show what can be lost when marginalisation is performed first and uncertainty quantification is applied only afterwards to the resulting predictive distribution. In particular, distinct generative mechanisms can induce the same marginal distribution for the observed outcome, while carrying different decompositions of epistemic and aleatoric uncertainty. Thus, uncertainty summaries computed after marginalisation may describe the predictive behaviour of the outcome but fail to recover the uncertainty structure that generated it.
\begin{itemize}
    \item \textbf{Case 1: Aleatoric uncertainty only.} 
    Assume $Y \sim \mathrm{Bernoulli}(p)$ with fixed $p = 0.5$. Here, uncertainty arises solely from the intrinsic randomness of the binary outcome.

    \item \textbf{Case 2: Aleatoric and epistemic uncertainty.} 
    Assume $p \sim \mathrm{Uniform}(0,1)$ and $Y \mid p \sim \mathrm{Bernoulli}(p)$. Here, uncertainty arises both from the intrinsic randomness of $Y$ conditional on $p$ and from uncertainty about the underlying success probability $p$.
\end{itemize}

In both cases, the marginal distribution of $Y$ satisfies $\mathbb{P}(Y=1)=0.5$, so that the observable outcome has the same Bernoulli distribution in each case. However, the underlying uncertainty structure differs fundamentally. In Case 1, all uncertainty is aleatoric. In Case 2, the total uncertainty combines aleatoric variability in $Y \mid p$ with epistemic uncertainty about $p$.

This illustrates that when uncertainty is summarised only through the marginal distribution of the binary outcome $Y$, distinct underlying sources of uncertainty may become indistinguishable. The marginal Bernoulli model captures the average predictive behaviour of the outcome, but it does not preserve the hierarchical structure of uncertainty that generated it. 

These cases show that identical marginal predictive distributions may arise from different generative mechanisms. In Case 1, the uncertainty is entirely aleatoric, because $p$ is fixed and randomness arises only from the Bernoulli outcome. In Case 2, the same marginal predictive probability is obtained only after marginalising over uncertainty in $p$, introducing an epistemic component. Thus, the marginal predictive distribution captures the observable behaviour of $Y$, but not the hierarchical structure that generated it. This motivates HSU as a representation that preserves the uncertainty structure prior to marginalisation.

\subsection{Metrics}\label{sec:methods-metrics}

Once the predictive distribution has been obtained, uncertainty can be summarised using scalar metrics that support comparison and interpretation. Standard approaches typically characterise dispersion or distributional spread, but they do not explicitly encode the relationship between uncertainty and a decision threshold. These metrics therefore provide useful comparators for HSU and WOP, while highlighting the additional decision-aware information introduced by the proposed framework.

\subsubsection{Variance-based metrics}

For a predictive mean $\bar p$, outcome-level uncertainty is often quantified as

\begin{equation}
TU_V(Y \mid x_{\mathrm{new}},AIA)=\bar p(1-\bar p)
\end{equation}

Epistemic variance may be estimated from predictive samples $p_b$ as

\begin{equation}
EU_V(Y \mid x_{\mathrm{new}},AIA)=
\frac{1}{B}\sum_{b=1}^B (p_b-\bar p)^2
\end{equation}

with aleatoric variance defined algebraically from $TU$ and $EU$ by

\begin{equation}
AU_V(Y \mid x_{\mathrm{new}},AIA)
=
TU_V(Y \mid x_{\mathrm{new}},AIA)
-
EU_V(Y \mid x_{\mathrm{new}},AIA).
\end{equation}

\subsubsection{Entropy-based metrics}

Entropy provides an alternative measure of dispersion

\begin{equation}
TU_E(Y \mid x_{\mathrm{new}},AIA)
=
-\left[
\bar p\log_2 \bar p
+
(1-\bar p)\log_2(1-\bar p)
\right]
\end{equation}

with expected entropy

\begin{equation}
AU_E(Y \mid x_{\mathrm{new}},AIA)
=
-\frac{1}{B}
\sum_{b=1}^B
\left[
p_b\log_2 p_b
+
(1-p_b)\log_2(1-p_b)
\right]
\end{equation}

and epistemic component is defined algebraically from $TU$ and $AU$

\begin{equation}
EU_E(Y \mid x_{\mathrm{new}},AIA)
=
TU_E(Y \mid x_{\mathrm{new}},AIA)
-
AU_E(Y \mid x_{\mathrm{new}},AIA).
\end{equation}

\subsection{Linear and logistic regression}\label{sec:methods-lin-and-logistic}
We use linear and logistic regression as reference models to clarify how predictive uncertainty is represented for continuous and binary outcomes. These models provide a useful bridge between classical statistical inference and the HSU framework, because they make explicit the distinction between uncertainty in model parameters, residual or outcome-level variability, and uncertainty in the resulting prediction.

\subsubsection{Predictive distributions for uncertainty quantification: continuous and binary outcomes}

We illustrate the preceding discussion using two classical models: multiple linear regression (continuous outcome) and multiple logistic regression (binary outcome). The linear regression model serves as a useful benchmark for understanding uncertainty propagation in a generative setting. Logistic regression helps illustrate where structural limitations arise when uncertainty is summarised solely at the outcome level.


\textbf{A standard multiple linear regression model is a special case} of Eq.~(3), and can be written as follows

\begin{equation}
Y \mid X \sim \mathcal{N}(\beta_0 + \beta_1 X_1 + \cdots + \beta_k X_k,\, \sigma^2).
\label{eq:linreg}
\end{equation}

For the Super Oracle (SO) and Regular Oracle (RO), prediction is straightforward because the structural parameters and variance are assumed known. Uncertainty can be expressed through reference intervals, prediction intervals, or through the law of iterated expectation.

For the AI Artisan (AIA), uncertainty arises because both $\beta$ and $\sigma^2$ must be estimated from finite data $D$. The predictive distribution of $Y$ for a new input $x_{\mathrm{new}}$ follows a Student-$t$ distribution with $n-k-1$ degrees of freedom. From this distribution, one obtains confidence intervals (epistemic uncertainty), an estimate of the residual variance (aleatoric uncertainty) and prediction intervals (total uncertainty).

The linear model provides an explicit structural decomposition of predictive uncertainty into irreducible variance $\sigma^2$ and estimation-driven variability that depends on the geometry of $x_{\mathrm{new}}$:

\begin{equation}
\operatorname{Var}(\hat{Y}_{\mathrm{new}}) =
\sigma^2 +
x_{\mathrm{new}}^\top (X^\top X)^{-1} x_{\mathrm{new}}\, \sigma^2 .
\label{eq:linregvar}
\end{equation}

This decomposition serves as a useful benchmark for understanding uncertainty propagation, which we used to propose HSU.

\begin{figure}
\centering
\includegraphics[width=0.5\linewidth]{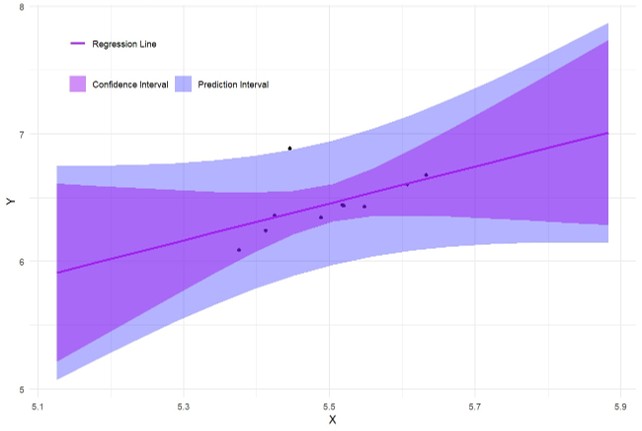}
\caption{Classical uncertainty decomposition in predictive models with continuous outcome $Y$. In a linear regression model, confidence intervals represent epistemic uncertainty, residual variance represent the aleatoric uncertainty and prediction intervals represent total uncertainty. HSU extends this logic to thresholded binary prediction by evaluating interval geometry relative to the decision threshold.}
\label{fig:fig3}
\end{figure}

The confidence and prediction interval for $Y$ include $x_{\mathrm{new}}^\top (X^\top X)^{-1} x_{\mathrm{new}}$ which is the Mahalanobis distance of $x_{\mathrm{new}}$ from the centre of the training data. For simple linear regression ($k$=1) this becomes 

\begin{equation}
\sqrt{x_{\mathrm{new}}^\top (X^\top X)^{-1} x_{\mathrm{new}}}
=
\sqrt{\frac{1}{n} + \frac{(x_{\mathrm{new}}-\bar{x})^2}{s_{XX}}},
\label{eq:mahalanobis}
\end{equation}

where $s_{XX}=\sum (x_i-\bar x)^2$. The widths of the confidence interval (CI) and prediction interval (PI) are therefore personalised and have an intuitive interpretation: the closer $x_{\mathrm{new}}$ lies to the centre of the training data $\bar{x}$, the narrower the intervals and the smaller the prediction variance, resulting in smaller epistemic and total uncertainty (Fig.~\ref{fig:fig3}).

Prediction intervals also support threshold-based decision rules. Let $c$ denote a decision threshold. A dominant decision exists when the PI lies entirely on one side of $c$; if the PI intersects $c$, the decision becomes sensitive to uncertainty. During the COVID-19 pandemic, for example, predicted hospital-bed occupancy was evaluated relative to capacity thresholds in precisely this way. Thus, interval geometry relative to a critical value determines both predictive uncertainty and decision robustness.

The linear model therefore provides a coherent framework in which uncertainty is quantified through interval width and evaluated relative to critical values. This structure permits a transparent separation between estimation-driven variability and irreducible noise while directly supporting threshold-based judgment.


\textbf{A standard multiple logistic regression model is a special case} of Eq.~[3], and can be written as follows
\begin{equation}
\begin{aligned}
Y_{i} \mid x_{i} &\sim \mathrm{Bernoulli}(p_{i}), \\
p_{i} &= \sigma(z_{i}), \\
z_{i} &= x_i' \beta, \\
\end{aligned}
\label{eq:classical_logit}
\end{equation}
where $\beta$ is a parameter vector (i.e. weights).

From the perspective of uncertainty quantification, two structural observations are relevant. Firstly, Eq.~(\ref{eq:classical_logit}) does not include a stochastic term at the level of the linear predictor $z_i$. Variability in the prediction of the outcome $Y$ arises through the Bernoulli sampling mechanism and through uncertainty in the parameter vector $\beta$. While this differs from the linear regression setting, it is not in itself problematic.

Secondly, the more consequential feature appears when deriving the predictive distribution of the outcome $Y$. Epistemic uncertainty in $\beta$ is integrated out, yielding a marginal Bernoulli distribution with mean $E[p \mid x_{i}, D]$. This marginalisation removes information about how variability is structured at the probability level.

To preserve the uncertainty structure, variability must instead be represented at the level of the linear predictor $z_i$ and propagated forward to the predictive risk $p_i$, where thresholding is applied.

These observations motivate the hierarchical formulation of predictive uncertainty developed in the main text, where variability is represented at the level of the latent predictor $z_i$ and propagated to the predictive risk.

\subsection{Algorithm}\label{sec:methods-algorithm}
We provide the computational procedure for implementing Hierarchical Structural Uncertainty (HSU). The algorithm operationalises the hierarchical generative model introduced in the Results section by estimating epistemic and aleatoric uncertainty, propagating these sources through the predictive model, and constructing the corresponding Window of Possibilities (WOP). Although the framework is presented using a logistic mixed-effects formulation (see Eq.~(27)), the procedure can be applied to a broad range of statistical and machine-learning models that produce probabilistic predictions (e.g. CNN model in our glaucoma example Section~\ref{sec:methoda-glauc}) and thus is model-agnostic. Algorithm 1 summarises the main computational steps.

\begin{algorithm}[H]
\caption{Prediction for a new subject via HSU framework}
\small
\begin{algorithmic}[1]

\State \textbf{Input.}
Validation data $D_V=\{(x_i,Y_i)\}_{i=1}^n$, classifier $m$ trained on data $D_T$, new subject $x_{\text{new}}$,
decision threshold $p_{th}$, confidence level $1-\alpha$, number of stochastic samples $B$.

\State \textbf{Model calibration.}
Use the classifier $m$ to obtain raw logits $z_i^{raw}$ for each subject from $D_V$. Estimate calibration parameters $(b_0,b_1)$ and latent random–effect variance $s_{e,z}^2$
from the hierarchical model (Eq. [3], in the main text)

\begin{equation}
\begin{aligned}
Y_{ij} \mid x_{ij} &\sim \mathrm{Bernoulli}(p_{ij}), \\
p_{ij} &= \sigma(z_{ij}), \\
z_{ij} &= b_0 + b_1 z_i^{raw} + e_j, \\
e_j &\sim \mathcal{N}(0,\sigma_e^2),
\end{aligned}
\label{eq:hier_logit_linear}
\end{equation}

\State \textbf{Point prediction, for the new subject.}
Compute the calibrated logit
\begin{equation}
\hat z_{\text{new}} = b_0 + b_1 z_{\text{new}}^{raw},
\end{equation}
and the point probability estimate using the sigmoid function $\sigma$
\begin{equation}
\hat p_{\text{new}} = \sigma(\hat z_{\text{new}}).
\end{equation}

\State \textbf{Epistemic uncertainty at logit level, for the new subject.}
Generate stochastic logits $\{z_{\text{new}}^{(b)}\}_{b=1}^B$
using bootstrap or test-time random dropout.
Define the epistemic logit interval
\begin{equation}
CIZ =
\Big[
Q(z_{\text{new}}^{(1)},\dots,z_{\text{new}}^{(B)};\alpha/2),
Q(z_{\text{new}}^{(1)},\dots,z_{\text{new}}^{(B)};1-\alpha/2)
\Big].
\end{equation}

\State \textbf{Aleatoric uncertainty at logit level, for the new subject.} This is done via simulation: generate a random sample from the estimated distribution of the random effects
\begin{equation}
e^{(b)} \sim N(0,s_{e,z}^2), b=1..B
\end{equation}

\State \textbf{Total predictive uncertainty at logit level, for the new subject.}
Construct predictive distribution
\begin{equation}
\tilde z_{\text{new}}^{(b)} = z_{\text{new}}^{(b)} + e^{(b)}.
\end{equation}
Define the predictive logit interval
\begin{equation}
PIZ =
\Big[
Q(\tilde z_{\text{new}}^{(1)},\dots,\tilde z_{\text{new}}^{(B)};\alpha/2),
Q(\tilde z_{\text{new}}^{(1)},\dots,\tilde z_{\text{new}}^{(B)};1-\alpha/2)
\Big].
\end{equation}

\State \textbf{Propagation of uncertainty from logit level to the probability level.} Apply the following transformations
\begin{equation}
\begin{aligned}
CIP &= \big[\sigma(CIZ_{LL}),\, \sigma(CIZ_{UL})\big],\\
PIP &= \big[\sigma(PIZ_{LL}),\, \sigma(PIZ_{UL})\big].
\end{aligned}
\end{equation}

\State \textbf{Propagation of uncertainty from probability to the thresholded prediction of the outcome} $\widehat{Y}_{p_{th}}$.
The thresholded prediction is defined as
\begin{equation}
\widehat{Y}_{p_{th}} = \mathbf{1}\{p \ge p_{th}\}.
\label{eq:thresholded_alg}
\end{equation}
Compute epistemic, aleatoric and total uncertainty
\begin{equation}
EU(\widehat{Y}_{p_{th}}\mid x_{new},\mathrm{AIA}) = \operatorname{Width}(PIP),
\end{equation}
\begin{equation}
AU(\widehat{Y}_{p_{th}}\mid x_{new},\mathrm{AIA}) = 1-2\min\{0.5,c\},
\end{equation}
\begin{equation}
TU = EU + AU,
\end{equation}
where $c$ is a threshold proximity
\begin{equation}
c = \inf\{c\ge 0: \Pr(|p-p_{th}|\le c)\ge \alpha\},
\end{equation}

\State \textbf{Output:}
For the new subject, output the calibrated $\hat p_{\text{new}}$, probability intervals $\{CIP,PIP\}$,
and the uncertainty values $\{EU,AU,TU\}$ of the thresholded prediction.

\end{algorithmic}
\end{algorithm}
\newpage

\subsection{Datasets}\label{sec:methods-datasets}
We provide here details on datasets, data processing, model training, uncetainty estimation and calibration.
\subsubsection{Glaucoma}
First, the proposed HSU methods were illustrated on glaucoma case detection from a retinal colour fundus image. A dataset was used that combines RIM-ONE~\cite{Fumero2011}, ORIGA~\cite{Zhang2010}, DRISHTI~\cite{Sivaswamy2014} and LAG~\cite{Li2019}. In total, there were 2,021 glaucomatous and 3,740 healthy fundus images. Specifically, in RIM-ONE, there were 74 glaucomatous and 85 non-glaucomatous, in ORIGA, 168 glaucomatous and 482 healthy, in DRISHTI, 69 glaucomatous and 31 healthy, in LAG, 1,710 glaucomatous and 3,142 healthy eyes. 

The dataset was partitioned into training and test data with a distribution of 70\% for training and 30\% for testing, ensuring a robust evaluation of the model's performance on unseen data. 

We trained a hierarchical model with random effects, i.e. the model Eq. [3] (from the Main Text) with CNN and logit link. We estimated the epistemic uncertainty via random dropout.

The calibration parameters were: $b_0$ = 0.343, $b_1$ = 2.482, and the standard deviation of e was 0.501, where the random effect is the origin of the dataset codes as four clusters: RIM-ONE, ORIGA, DRISHTI and LAG.

\subsubsection{Mild Cognitive Impairment} Secondly, we illustrate the proposed HSU methods on the task of predicting if a person converts to MCI within four years. The data used in this analysis were from the National Alzheimer’s Coordinating Centre (NACC) and are current as of October 2024, with participant visits dating back to 2005~\cite{Beekly2004NACC}. On average, each participant was followed for 4.5 years. The final dataset includes 7,176 participants, with 66.5\% (4,775) classified as healthy and 33.5\% (2,401) diagnosed with Mild Cognitive Impairment (MCI). 

We trained a hierarchical model with a logit link. We split the data into training and testing subsets in a 70:30 ratio, resulting in 5,023 participants in the training set and 2,153 in the testing set. This split maintains the same ratio of healthy to MCI participants (66.5\% to 33.5\%) as found in the overall dataset. 
The epistemic uncertainty was estimated via bootstrap.

The calibration parameters were: $b_0$=0.1137, $b_1$=1.0192, standard deviation of random effect $e$ being 0.2297, where the cluster effect was “Independence” and had four values: 1) Able to live independently, 2) Requires some assistance with complex activities, 3) Requires some assistance with basic activities and 4) Completely dependent.

\subsubsection{Blood vessels segmentation in retina} The third example to illustrate HSU is a pixel-wise segmentation of blood vessels, using deep neural nets, and then random dropout. FIVES dataset~\cite{Jin2022}, containing 800 high-resolution colour fundus images with pixel-wise manual annotations. 

A convolutional neural network was trained for vessel segmentation, and predictive uncertainty was estimated using Monte Carlo dropout, yielding predictive distributions for the probability of vessel presence at each pixel. The model did not include hierarchical random effects, so uncertainty in the predictive probability arose from model uncertainty only. No post-hoc calibration was applied.

\subsection{Methodological comparison of metrics} \label{sec:methods-comparison}

We provide a qualitative comparison of WOP with predictive variance and predictive entropy, two widely used uncertainty summaries. The comparison examines the extent to which each method captures distributional characteristics, supports threshold-based decision-making, and preserves the structural decomposition of uncertainty  (Table~\ref {tab:ml}). The aim is not to identify a universally superior metric, but to clarify the distinct information provided by each representation.

\begin{table}[ht]
\centering
\caption{Comparison of conventional uncertainty metrics and the WOP framework.}
\label{tab:metric-comparison}
\scriptsize
\renewcommand{\arraystretch}{1.25}
\setlength{\tabcolsep}{3pt}

\begin{tabular}{p{2.2cm} p{1.05cm} p{1.05cm} p{1.05cm} p{1.05cm} p{1.05cm} p{1.05cm} p{1.05cm}}
\toprule
& \multicolumn{3}{c}{\parbox[c]{3.15cm}{\centering \textbf{Distributional}\\ \textbf{properties}}}
& \multicolumn{2}{c}{\parbox[c]{2.10cm}{\centering \textbf{Decision-theoretic}\\ \textbf{properties}}}
& \multicolumn{2}{c}{\parbox[c]{2.10cm}{\centering \textbf{Constructional}\\ \textbf{properties}}} \\
\cmidrule(lr){2-4} \cmidrule(lr){5-6} \cmidrule(lr){7-8}

\textbf{Method}
& \rotatebox{90}{\parbox{2.8cm}{\centering EU Invariant under location shift}}
& \rotatebox{90}{\parbox{2.8cm}{\centering EU Robust to non-normality}}
& \rotatebox{90}{\parbox{2.8cm}{\centering EU Reflects the whole distribution}}
& \rotatebox{90}{\parbox{2.8cm}{\centering TU Flexible for any decision threshold}}
& \rotatebox{90}{\parbox{2.8cm}{\centering Direct decision-scale interpretability}}
& \rotatebox{90}{\parbox{2.8cm}{\centering Defined on predictive distribution of $p$}}
& \rotatebox{90}{\parbox{2.8cm}{\centering AU defined structurally}}
\\
\midrule

Entropy
& \multicolumn{1}{c}{--}
& \multicolumn{1}{c}{$\checkmark$}
& \multicolumn{1}{c}{$\checkmark$}
& \multicolumn{1}{c}{--}
& \multicolumn{1}{c}{--}
& \multicolumn{1}{c}{--}
& \multicolumn{1}{c}{--} \\

Variance
& \multicolumn{1}{c}{$\checkmark$}
& \multicolumn{1}{c}{--}
& \multicolumn{1}{c}{--}
& \multicolumn{1}{c}{--}
& \multicolumn{1}{c}{$\sim$}
& \multicolumn{1}{c}{--}
& \multicolumn{1}{c}{--} \\

WOP
& \multicolumn{1}{c}{$\checkmark$}
& \multicolumn{1}{c}{$\checkmark$}
& \multicolumn{1}{c}{--}
& \multicolumn{1}{c}{$\checkmark$}
& \multicolumn{1}{c}{$\checkmark$}
& \multicolumn{1}{c}{$\checkmark$}
& \multicolumn{1}{c}{$\checkmark$} \\

\bottomrule
\end{tabular}

\vspace{2mm}
\footnotesize{
$\checkmark$ indicates that the property is directly supported;
-- indicates that it is not directly supported;
$\sim$ indicates partial support.
}
\end{table}


\backmatter





\bmhead{Acknowledgements}

GC, MB, ML, SO, SC, ENB were funded by MIT-Slovakia Seed Fund MISTI; GC was also funded by the EU NextGenerationEU through the Recovery and Resilience Plan for Slovakia under the project No. 09I03-03-V04-00464.

\bibliography{sn-bibliography}

@article{Herbei2006,
  author  = {Herbei, Rina and Wegkamp, Marten H.},
  title   = {Classification with Reject Option},
  journal = {The Canadian Journal of Statistics},
  volume  = {34},
  number  = {4},
  pages   = {709--721},
  year    = {2006},
  doi     = {10.1002/cjs.5550340410}
}

@article{Chow1970,
  author  = {Chow, C. K.},
  title   = {On Optimum Recognition Error and Reject Tradeoff},
  journal = {IEEE Transactions on Information Theory},
  volume  = {16},
  number  = {1},
  pages   = {41--46},
  year    = {1970},
  doi     = {10.1109/TIT.1970.1054406}
}

@book{Berger1985,
  author    = {Berger, James O.},
  title     = {Statistical Decision Theory and Bayesian Analysis},
  edition   = {2},
  publisher = {Springer},
  address   = {New York},
  year      = {1985},
  isbn      = {978-0-387-96098-2}
}

@book{DeGroot2004,
  author    = {DeGroot, Morris H.},
  title     = {Optimal Statistical Decisions},
  publisher = {John Wiley \& Sons, Ltd},
  doi = {https://doi.org/10.1002/0471729000.fmatter},
  address = {New Jersey},
  year = {2004}
}

@article{Shannon1948,
  author  = {Shannon, Claude E.},
  title   = {A Mathematical Theory of Communication},
  journal = {Bell System Technical Journal},
  volume  = {27},
  number  = {3},
  pages   = {379--423},
  year    = {1948},
  doi     = {10.1002/j.1538-7305.1948.tb01338.x}
}

@inproceedings{Kendall2017,
  author    = {Kendall, Alex and Gal, Yarin},
  title     = {What Uncertainties Do We Need in Bayesian Deep Learning for Computer Vision?},
  booktitle = {Advances in Neural Information Processing Systems 30 (NeurIPS 2017)},
  pages     = {5580--5590},
  year      = {2017},
  address   = {Long Beach, CA, USA}
}

@article{Gneiting2007,
    author = {Gneiting, Tilmann and Balabdaoui, Fadoua and Raftery, Adrian E.},
    title = {Probabilistic Forecasts, Calibration and Sharpness},
    journal = {Journal of the Royal Statistical Society Series B: Statistical Methodology},
    volume = {69},
    number = {2},
    pages = {243-268},
    year = {2007},
    month = {03},
    issn = {1369-7412},
    doi = {10.1111/j.1467-9868.2007.00587.x}
}

@inproceedings{Lakshminarayanan2017,
author = {Lakshminarayanan, Balaji and Pritzel, Alexander and Blundell, Charles},
title = {Simple and scalable predictive uncertainty estimation using deep ensembles},
year = {2017},
isbn = {9781510860964},
publisher = {Curran Associates Inc.},
address = {Red Hook, NY, USA},
booktitle = {Proceedings of the 31st International Conference on Neural Information Processing Systems},
pages = {6405–6416},
numpages = {12},
location = {Long Beach, California, USA},
series = {NIPS'17}
}

@article{Hullermeier2021,
  author = {H{\"u}llermeier, Eyke and Waegeman, Willem},
  title = {Aleatoric and epistemic uncertainty in machine learning: an introduction to concepts and methods},
  journal = {Machine Learning},
  volume = {110},
  pages = {457--506},
  year = {2021},
  doi = {10.1007/s10994-021-05946-3}
}

@article{Gawlikowski2023,
  author = {Gawlikowski, Jakob and others},
  title = {A survey of uncertainty in deep neural networks},
  journal = {Artificial Intelligence Review},
  volume = {56},
  pages = {1513--1589},
  year = {2023},
  doi = {10.1007/s10462-023-10562-9}
}

@inproceedings{Gal2016,
  author = {Gal, Yarin and Ghahramani, Zoubin},
  title = {Dropout as a Bayesian approximation: Representing model uncertainty in deep learning},
  booktitle = {Proceedings of the 33rd International Conference on Machine Learning},
  volume = {48},
  pages = {1050--1059},
  year = {2016}
}

@article{Leibig2017,
  author = {Leibig, Christian and Allken, Vincent and Ayhan, Murat S. and others},
  title = {Leveraging uncertainty information from deep neural networks for disease detection},
  journal = {Scientific Reports},
  volume = {7},
  pages = {17816},
  year = {2017},
  doi = {10.1038/s41598-017-17876-z}
}

@article{Whata2024,
  author = {Whata, A. and Dibeco, K. and Madzima, K. and Obagbuwa, I.},
  title = {Uncertainty quantification in multi-class image classification using chest X-ray images of COVID-19 and pneumonia},
  journal = {Frontiers in Artificial Intelligence},
  volume = {7},
  pages = {1410841},
  year = {2024},
  doi = {10.3389/frai.2024.1410841}
}

@article{Yang2024,
  author = {Yang, T. and Qiao, Y. and Lee, B.},
  title = {Towards trustworthy cybersecurity operations using Bayesian deep learning to improve uncertainty quantification of anomaly detection},
  journal = {Computers \& Security},
  volume = {144},
  pages = {103909},
  year = {2024},
  doi = {10.1016/j.cose.2024.103909}
}

@article{Timans2023,
  author = {Timans, A. and Wiedemann, N. and Kumar, N. and Hong, Y. and Raubal, M.},
  title = {Uncertainty Quantification for Image-based Traffic Prediction Across Cities},
  journal = {arXiv preprint arXiv:2308.06129},
  year = {2023}
}

@article{Lorenzi2019,
  author = {Lorenzi, M. and Filippone, M. and Frisoni, G. B. and Alexander, D. C. and Ourselin, S.},
  title = {Probabilistic disease progression modeling to characterize diagnostic uncertainty},
  journal = {NeuroImage},
  volume = {190},
  pages = {56--68},
  year = {2019},
  doi = {10.1016/j.neuroimage.2017.08.059}
}

@article{Ahmed2023,
  author = {Ahmed, S. and Yousuf, M. A. and Monowar, M. M. and Hamid, A. and Alassafi, M. O.},
  title = {Multimodal depression classification with uncertainty approximation},
  journal = {IEEE Access},
  volume = {11},
  pages = {99847--99861},
  year = {2023},
  doi = {10.1109/ACCESS.2023.3315243}
}

@article{Hughes2017,
  author = {Hughes, D. M. and Kom{\'a}rek, A. and Bonnett, L. J. and Czanner, G. and Garc{\'i}a-Fi{\~n}ana, M.},
  title = {Dynamic classification using credible intervals in longitudinal discriminant analysis},
  journal = {Statistics in Medicine},
  volume = {36},
  number = {24},
  pages = {3858--3874},
  year = {2017},
  doi = {10.1002/sim.7397}
}

@article{Hughes2018,
  author = {Hughes, D. M. and others},
  title = {Identification of patients who will not achieve seizure remission within 5 years on AEDs},
  journal = {Neurology},
  volume = {91},
  number = {22},
  pages = {e2035--e2044},
  year = {2018},
  doi = {10.1212/WNL.0000000000006564}
}

@article{Huang2023,
  author = {Huang, L. and Ruan, S. and Yucheng, X. and Feng, M.},
  title = {A review of uncertainty quantification in medical image analysis},
  journal = {Medical Image Analysis},
  volume = {97},
  pages = {103223},
  year = {2023},
  doi = {10.1016/j.media.2024.103223}
}

@article{Wang2019,
  author = {Wang, G. and Li, W. and Aertsen, M. and Deprest, J. and Ourselin, S. and Vercauteren, T.},
  title = {Aleatoric uncertainty estimation with test-time augmentation for medical image segmentation},
  journal = {Neurocomputing},
  volume = {338},
  pages = {34--45},
  year = {2019}
}

@article{Beekly2004NACC,
  author    = {Beekly, Duane L. and Ramos, Eliza M. and van Belle, Gerald and Deitrich, William and Clark, Annette D. and Jacka, Mary E. and Kukull, Walter A. and NIA-Alzheimer's Disease Centers},
  title     = {The National Alzheimer's Coordinating Center (NACC) database: An Alzheimer disease database},
  journal   = {Alzheimer Disease and Associated Disorders},
  year      = {2004},
  volume    = {18},
  number    = {4},
  pages     = {270--277},
  doi       = {10.1097/01.wad.0000142473.20746.b7}
}

@article{Mena2021,
  author = {Mena, J. and Pujol, O. and Vitri{\`a}, J.},
  title = {A survey on uncertainty estimation in deep learning classification systems from a Bayesian perspective},
  journal = {ACM Computing Surveys},
  volume = {54},
  number = {193},
  pages = {1--35},
  year = {2021},
  doi = {10.1145/3477140}
}

@article{Ghahramani2015,
  author = {Ghahramani, Zoubin},
  title = {Probabilistic machine learning and artificial intelligence},
  journal = {Nature},
  volume = {521},
  pages = {452--459},
  year = {2015},
  doi = {10.1038/nature14541}
}

@book{Walley1991,
  author = {Walley, Peter},
  title = {Statistical Reasoning with Imprecise Probabilities},
  publisher = {Chapman and Hall},
  address = {London},
  year = {1991}
}

@book{Shafer1976,
  author = {Shafer, Glenn},
  title = {A Mathematical Theory of Evidence},
  publisher = {Princeton University Press},
  address = {Princeton},
  year = {1976}
}

@article{Smets1994,
  author = {Smets, Philippe and Kennes, Robert},
  title = {The Transferable Belief Model},
  journal = {Artificial Intelligence},
  volume = {66},
  pages = {191--243},
  year = {1994}
}

@article{Dubois1996,
  author = {Dubois, Didier and Prade, Henri M. and Smets, Philippe},
  title = {Representing Partial Ignorance},
  journal = {IEEE Transactions on Systems, Man, and Cybernetics - Part A: Systems and Humans},
  volume = {26},
  number = {3},
  pages = {361--377},
  year = {1996}
}

@incollection{Dubois1998,
  author = "Dubois, Didier and Prade, Henri",
  title = "Possibility theory: qualitative and quantitative aspects",
  booktitle = "Handbook of Defeasible Reasoning and Uncertainty Management Systems",
  pages = "169--226",
  address = "Heidelberg Germany",
  publisher = "Kluwer Academic Publishers",
  year = "1998"
}

@inproceedings{vanAmersfoort2020,
  author = {van Amersfoort, Joost and Smith, Lewis and Teh, Yee W. and Gal, Yarin},
  title = {Uncertainty Estimation Using a Single Deep Deterministic Neural Network},
  booktitle = {International Conference on Machine Learning},
  volume = {119},
  year = {2020}
}

@article{Tjur1998,
  author = {Tjur, Tue},
  title = {Nonlinear regression, quasi likelihood, and overdispersion in generalized linear models},
  journal = {The American Statistician},
  volume = {52},
  number = {3},
  pages = {222--227},
  year = {1998}
}

@article{Li2011,
  author = {Li, B. and Lingsma, H. F. and Steyerberg, E. W. and Lesaffre, E.},
  title = {Logistic random effects regression models: a comparison of statistical packages},
  journal = {BMC Medical Research Methodology},
  volume = {11},
  pages = {77},
  year = {2011},
  doi = {10.1186/1471-2288-11-77}
}

@article{Browne2005,
  author = {Browne, W. J. and Subramanian, S. V. and Jones, K. and Goldstein, H.},
  title = {Variance partitioning in multilevel logistic models that exhibit overdispersion},
  journal = {Journal of the Royal Statistical Society Series A},
  volume = {168},
  number = {3},
  pages = {599--613},
  year = {2005}
}

@article{Shall1991,
  author = {Shall, R.},
  title = {Estimation in generalized linear models with random effects},
  journal = {Biometrika},
  volume = {78},
  number = {4},
  pages = {719--727},
  year = {1991}
}

@article{Breslow1993,
  author = {Breslow, Norman E. and Clayton, David G.},
  title = {Approximate inference in generalized linear mixed models},
  journal = {Journal of the American Statistical Association},
  volume = {88},
  number = {421},
  year = {1993}
}

@article{Liang1986,
  author = {Liang, K. Y. and Zeger, S. L.},
  title = {Longitudinal data analysis using generalized linear models},
  journal = {Biometrika},
  volume = {73},
  pages = {13--22},
  year = {1986}
}

@article{Prentice1988,
  author = {Prentice, R. L.},
  title = {Correlated binary regression with covariates specific to each observation},
  journal = {Biometrics},
  volume = {44},
  pages = {1033--1048},
  year = {1988}
}

@inproceedings{Fumero2011,
  author = {Fumero, F. and Alay{\'o}n, S. and S{\'a}nchez, J. L. and Sigut, J. and Gonzalez-Hernandez, M.},
  title = {RIM-ONE: An open retinal image database for optic nerve evaluation},
  booktitle = {International Symposium on Computer-Based Medical Systems},
  pages = {1--6},
  year = {2011}
}

@inproceedings{Zhang2010,
  author = {Zhang, Z. and Yin, R. and Liu, J. and Wong, W. K. and Wong, T. Y.},
  title = {ORIGA-light: An online retinal fundus image database for glaucoma analysis},
  booktitle = {IEEE Engineering in Medicine and Biology Society Conference},
  pages = {3065--3068},
  year = {2010}
}

@inproceedings{Sivaswamy2014,
  author = {Sivaswamy, J. and Krishnadas, S. R. and Joshi, G. D. and Jain, M. and Ujjwal, K.},
  title = {Retinal image dataset for optic nerve head segmentation},
  booktitle = {IEEE International Symposium on Biomedical Imaging},
  pages = {53--56},
  year = {2014}
}

@inproceedings{Li2019,
  author = {Li, L. and Cheng, J. and Wong, D. W. K. and Liu, J. and Tan, N. M.},
  title = {Attention-based glaucoma detection: a large-scale database and CNN model},
  booktitle = {IEEE/CVF Conference on Computer Vision and Pattern Recognition},
  pages = {10571--10580},
  year = {2019}
}

@article{Jin2022,
  author = {Jin, K. and others},
  title = {FIVES: A fundus image dataset for artificial intelligence-based vessel segmentation},
  journal = {Scientific Data},
  volume = {9},
  pages = {475},
  year = {2022}
}

@book{Gelman2013,
    author = {Andrew Gelman and John B. Carlin and Hal S. Stern and David B. Dunson and Aki Vehtari and Donald B. Rubin},
    title = {Bayesian Data Analysis},
    edition = {3},
    publisher = {CRC Press},
    year = {2013},
    address = {Boca Raton}
    }

@book{Wasserman2004,
    author = {Larry Wasserman},
    title = {All of Statistics: A Concise Course in Statistical Inference},
    publisher = {Springer},
    year = {2004},
    address = {New York}}

\end{document}